\documentclass[sigconf,nonacm]{acmart}
\usepackage{array,booktabs,multirow,graphicx,subcaption,xspace,amsmath,adjustbox}
\usepackage[normalem]{ulem}

\setcopyright{none}
\newcommand{\disagreeD}{42\%}

\newcommand{\splitD}{2\%}

\newcommand{\disagreeMaseD}{11\%}
\newcommand{\disagreePostD}{38\%}

\newcommand{\tsfmRawC}{0.15--0.21}

\newcommand{\snaiveC}{0.21}

\newcommand{\disagreeC}{33\%}

\newcommand{\nTasksC}{54}
\newcommand{\splitC}{3\%}

\newcommand{\disagreeMaseC}{8\%}
\newcommand{\disagreePostC}{30\%}

\newcommand{\wqlBetterC}{42--53}
\newcommand{\succWinC}{15--18}
\newcommand{\succLossC}{14--16}

\newcommand{\tsfmRawB}{0.25--0.37}

\newcommand{\snaiveB}{0.29}

\newcommand{\disagreeB}{33\%}

\newcommand{\splitB}{11\%}

\newcommand{\disagreeMaseB}{10\%}
\newcommand{\disagreePostB}{31\%}

\newcommand{\decOnlyC}{31\%}
\newcommand{\decOnlyB}{36\%}
\newcommand{\decOnlyD}{27\%}
\newcommand{\splitTimeC}{6\%}
\newcommand{\splitTimePostC}{9\%}
\newcommand{\sameWrapC}{30\%}
\newcommand{\sameWrapPostC}{27\%}
\newcommand{\maseSamePairsC}{8\%}
\newcommand{\esSuccC}{31\%}
\newcommand{\vsSuccC}{25\%}
\newcommand{\wqlEsC}{8\%}
\newcommand{\wqlVsC}{19\%}

\begin{document}

\title{Are Time Series Foundation Models Ready for Real-World Deployment? A Benchmark of Real-World Laws, Paths and Events}

\author{Xihao Piao}
\affiliation{\institution{SANKEN, The University of Osaka}\city{Osaka}\country{Japan}}
\email{park88@sanken.osaka-u.ac.jp}
\author{Zheng Chen}
\affiliation{\institution{SANKEN, The University of Osaka}\city{Osaka}\country{Japan}}
\email{chenz@sanken.osaka-u.ac.jp}
\author{Yasuko Matsubara}
\affiliation{\institution{SANKEN, The University of Osaka}\city{Osaka}\country{Japan}}
\email{yasuko@sanken.osaka-u.ac.jp}
\author{Yasushi Sakurai}
\affiliation{\institution{SANKEN, The University of Osaka}\city{Osaka}\country{Japan}}
\email{yasushi@sanken.osaka-u.ac.jp}

\renewcommand{\shortauthors}{Piao et al.}

\begin{abstract}
Time series foundation models (TSFMs) halve the per-step error of seasonal naive, measured by the weighted quantile loss (WQL), on today's leaderboards. Are their forecasts more usable? We present UseCast, a zero-shot benchmark that asks each forecast three kinds of question, fixed in advance. Does it keep the laws the data's publisher documents, such as ``a rain total never falls''? Are its sample paths as realistic as the series? Does it get events right, such as ``will demand exceed its recent peak''? A forecast succeeds on a \emph{window} (one series over one evaluation period) only if every answer is right and its error is not much worse than that of seasonal naive. UseCast has 55 tasks from public data whose evaluation windows all lie in 2026, after the release of every model we test, plus the 100 fev-bench tasks and 32 synthetic tasks; each question about how values move together is first tested on synthetic data, where it must tell the true forecast apart from rearranged forecasts with the same WQL.
On the 2026 tasks, five quantile-only TSFMs have about half the WQL of seasonal naive (0.48--0.59 times), yet as delivered they succeed on 15--21\% of windows, against 21\% for seasonal naive and 30\% for copying random past blocks of the series. Three gaps that per-step error cannot see explain the difference. \emph{Laws}: a broken documented law is the first failure in 54\% of windows; a law fix that only rounds, clips and reconciles the delivered values using the task card, released as UseCast's second official score (added after the first scores), doubles success to 33--41\%. \emph{Paths}: TSFMs that output their own sample paths pass the realism check on 13--31\% of tasks, and on 39--52\% when the same forecasts are turned into paths that follow the series' own shape. \emph{Events}: even after the fix, 59--67\% of windows fail, and a wrong threshold decision is the most common first failure (28--31\% of windows). WQL and deployment success pick different winners on a third of the system pairs (where neither measure ties), whereas two per-step error measures disagree on only 8\%. Finally, we price ten actions taken from the forecasts. With paths built from the series, every quantile-only TSFM costs less than seasonal naive on every action, so their value is real. Ranked by WQL, systems barely follow their cost when sizing capacity for the largest jump (Spearman 0.22) or raising an alarm once 10\% of paths cross a threshold (0.38); ranked by UseCast's realism check and threshold call, paired with these actions after seeing the results, they do (0.52 and 0.56). Toto has the fifth-best WQL, yet is the second most expensive for the largest jump. This pricing is post hoc.
\end{abstract}

\begin{teaserfigure}
  \includegraphics[width=\textwidth]{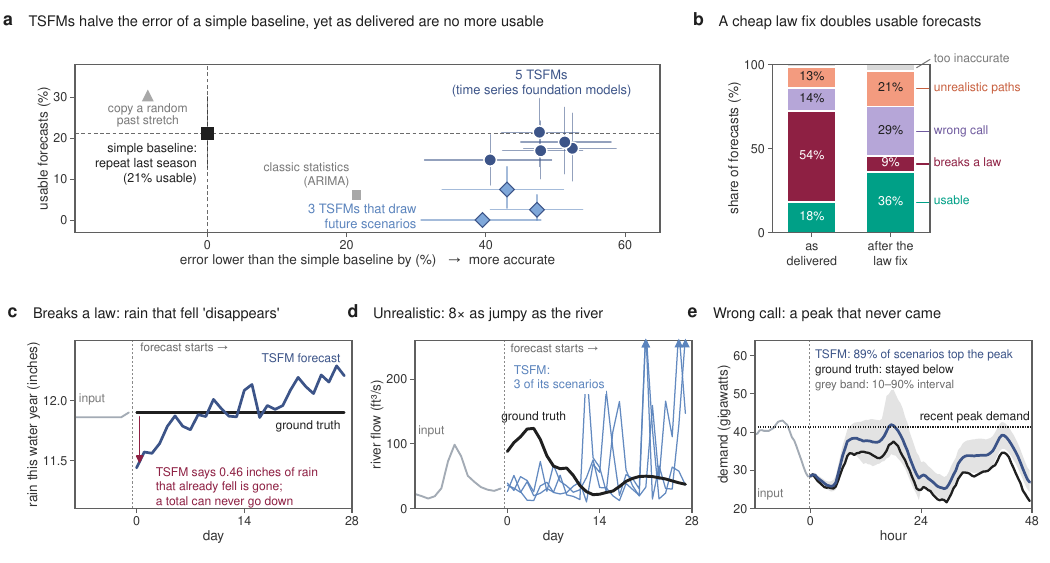}
  \caption{\textbf{Time series foundation models (TSFMs) halve the leaderboard error, yet as delivered they are not more usable; the failures are ones per-step error cannot see.} Plain words map to paper terms: simple baseline = seasonal naive; error = WQL; usable = every check passed (deployment success); future scenarios = sample paths; copy a random past stretch = block bootstrap. (a) 2026 tasks, as delivered; circles: TSFMs that output quantiles, diamonds: TSFMs that draw their own scenarios; bars: 95\% intervals from resampling the 54 tasks. (b) First failing check per window, mean over the five quantile-only TSFMs, before and after the law fix (rounding and clipping the delivered values, a post-hoc step); the three failure kinds are the three gaps. (c--e) One real 2026 forecast per gap (native data): a California rain gauge (Chronos-2), a river gauge (three of Toto's 100 paths), and Great Britain's electricity demand (Chronos-2; band: 10--90\% interval; 89\% of the paths built from its quantiles by our fixed wrapper (\S\ref{sec:benchmark}) exceed the recent peak). Details: \S\ref{sec:results}--\ref{sec:cases}.}
  \label{fig:teaser}
\end{teaserfigure}

\maketitle

\section{Introduction}
\label{sec:intro}

On today's leaderboards, time series foundation models (TSFMs) have about half the per-step error of seasonal naive, the forecast that repeats the last season. fev-bench~\cite{fevbench} and GIFT-Eval~\cite{gifteval}, the benchmarks used to compare TSFMs, score each forecast step against the ground truth and average, mainly with the weighted quantile loss (WQL). But a forecast is made to be used: \emph{Can solar power be negative? Can a water-year rain total fall? Can the dew point exceed the air temperature? Will a country's electricity demand exceed its recent peak in the next two days?} The real world has laws, a forecast's sample paths should move as the series does, and users act on objective events. Per-step error checks none of these.

Given a zero-shot forecast on fresh data, how can we tell whether it keeps the laws its data obey, moves realistically, and gets the events right? And does a lower WQL mean a more usable forecast?

\begin{quote}
\emph{Informal Problem 1.} \textbf{Given} a zero-shot forecasting system and public series whose publishers document their laws, \textbf{find} whether its forecasts keep those laws, move realistically and answer the questions users act on, and \textbf{report} the share of windows where every answer is right, next to WQL.
\end{quote}

\paragraph{Preview of our results.} Figure~\ref{fig:teaser} tells the story. On fresh 2026 data, five TSFMs that output quantiles have 0.48--0.59 times the WQL of seasonal naive, yet as delivered they are usable on 15--21\% of windows, against 21\% for seasonal naive and 30\% for copying random past blocks of the series (a). Three gaps that per-step error cannot see explain this. \emph{Laws}: forecasts in which rain that has already fallen disappears (c); a broken documented law is the first failure in 54\% of windows (b). \emph{Paths}: sample paths eight times jumpier than the river they forecast (d). \emph{Events}: a forecast that predicts, with 89\% of its sample paths, a demand peak that did not come (e). The first gap is cheap to close: rounding and clipping the delivered values doubles usable windows, after which wrong calls and unrealistic paths dominate the failures (b). The second depends on how paths are built: when the same forecasts are turned into paths that follow the series' own shape, the realism check passes on 39--52\% of tasks instead of 13--31\% (\S\ref{sec:cases}). The third remains open. These failures are not an artefact of how we build paths from quantiles: facts are judged on the values delivered, and TSFMs that deliver their own paths are less usable still. Judged by usability rather than WQL, the leaderboard also reorders. Finally, pricing ten actions taken from the forecasts shows that quantile-only TSFMs cost less than seasonal naive on every action, and that what counts as a good forecast depends on its use (\S\ref{sec:decisions}).

\paragraph{Contributions.} We present UseCast, a benchmark that scores a forecast by the answers it gives. It has the following properties:
\begin{itemize}
  \item \textbf{Use-based.} Success counts right answers to questions written in advance: facts and relations from the publishers' documentation, and on almost every task a threshold decision and a realism check; WQL is reported next to it.
  \item \textbf{Fresh.} Its 55 tasks from public data have all evaluation windows in 2026, after the release of every model we test; 100 fev-bench tasks and 32 synthetic tasks with a known exact forecast (28 scored) complete it.
  \item \textbf{Validated.} A question about the joint path is used only if, on synthetic tasks, it separates the exact forecast from \emph{impostors}: forecasts with the same per-step distributions, hence the same WQL, but rearranged paths.
  \item \textbf{Diagnostic and fixable.} For every failed window it reports the first check that fails. A law fix that uses only the task card, released as a second official score, doubles usable windows; it does not fix unrealistic paths or wrong events, and the first failing check tells them apart.
  \item \textbf{Priced.} UseCast keeps every system's paths, so actions taken from them can be priced; its checks then tell which system suits which use, where WQL alone cannot.
\end{itemize}
Table~\ref{tab:capability} compares these properties with existing benchmarks. Section~\ref{sec:benchmark} presents UseCast, Section~\ref{sec:results} the paradox, Section~\ref{sec:cases} the three gaps behind it and what closes each, and Section~\ref{sec:decisions} what a good forecast is for different uses.

\begin{table}[t]
\caption{Properties of forecasting benchmarks (\S\ref{sec:related}); diagnostic is left out because it needs pass/fail checks. Only UseCast has all three. $\circ$: partly.}
\label{tab:capability}
\small
\begin{tabular}{@{}lccc@{}}
\toprule
Benchmark & Use-based & Fresh & Validated\\
\midrule
fev-bench~\cite{fevbench}, GIFT-Eval~\cite{gifteval} & -- & -- & --\\
TIME~\cite{qiao2026time}, TempusBench~\cite{goktas2026tempusbench} & -- & \checkmark & --\\
CiK~\cite{cik} & $\circ$ & $\circ$ & --\\
UseCast (ours) & \checkmark & \checkmark & \checkmark\\
\bottomrule
\end{tabular}
\end{table}

\section{UseCast: Forecast, then Ask}
\label{sec:benchmark}
UseCast treats a forecast the way its user does: it asks the forecast questions and checks the answers against what really happened. A \emph{window} is one series over one evaluation period; a \emph{system} (a TSFM, a statistical model, or either followed by post-processing) sees only the input series, the frequency, the horizon and the target names, and returns 100 sample paths or nine quantiles per step. The questions are hidden from it. The four kinds of question below map onto the three gaps of the introduction: facts and relations test the \emph{laws}, realism tests the \emph{paths}, and decisions test the \emph{events}.

\paragraph{Four kinds of question.} Each question is a fixed rule applied to the ground truth and to the forecast (Table~\ref{tab:questions}). \emph{Facts} and \emph{relations} are the laws the data's publisher documents: a running total never falls, generation by fuel adds up to total generation, the dew point never exceeds the temperature. A \emph{decision} is the event a user acts on: will the series exceed its recent 95th percentile within the horizon? The forecast answers ``yes'' if at least half of its paths do. \emph{Realism} asks whether the paths are about as rough (mean absolute step-to-step change) and as spiky as the series itself. A window is \emph{in band} if these two values lie within the range seen in the recent input (5th to 95th percentile over stretches of the same length). The realism check is made once per task, against the ground truth: on the river task of \S\ref{sec:cases}, the ground truth is in band on 39\% of windows, so a system passes if its paths are in band on at least 29\% (10 points less). A system that fails the check fails every window of that task.

\begin{table}[t]
\centering\small
\setlength{\tabcolsep}{3pt}
\caption{The four kinds of question, with examples from the 2026 tasks, and the number of 2026 and fev-bench tasks that ask each kind (realism is asked only on tasks with a horizon of at least 8 steps).}
\label{tab:questions}
\begin{tabular}{@{}>{\raggedright}p{0.13\columnwidth}>{\raggedright}p{0.37\columnwidth}>{\raggedright\arraybackslash}p{0.22\columnwidth}rr@{}}
\toprule
Kind & Question (example) & The forecast passes if & \shortstack{2026\\tasks} & \shortstack{fev-\\bench}\\
\midrule
Fact & values are non-negative, whole numbers, within bounds, or a running total that never falls (bicycle counts are whole numbers) & no delivered value breaks it & 23 & 30\\
Relation & an accounting identity, an inequality, or a relation across steps (generation by fuel adds up to total generation; dew point $\le$ temperature) & every path satisfies it & 19 & 10\\
Decision & will the series exceed its recent 95th percentile within the horizon? & its answer equals the ground truth's & 49 & 90\\
Realism & are the forecast's roughness and largest spike typical of this series? & the check passes & 50 & 90\\
\bottomrule
\end{tabular}
\end{table}

\paragraph{Usable means every answer is right.}
\label{sec:success}
A window \emph{succeeds} if every required fact, relation and decision passes, the task's realism check passes, and its WQL is at most 1.1 times that of seasonal naive (the \emph{accuracy guard}: a forecast far from the ground truth does not count, even with right answers). A system's \emph{deployment success} (in plain words, the share of \emph{usable} forecasts) is its share of windows that succeed, averaged over tasks with equal weight. For every failed window we record the first check that fails, in the order laws (facts, then relations), threshold call, realism, accuracy guard; this first failure tells the gaps apart.

\paragraph{Fresh data.} The 55 tasks of the main set (54 scored: one has no question left after filtering) come from public sources whose publishers document what the numbers mean: power grids, rivers, snowpack, weather stations, hospitals, public finance and traffic counters (Appendix~\ref{app:taskbuild}). Every evaluation window lies in 2026, after the release of every model we test, so no model has seen the ground truth. We also annotate the 100 tasks of fev-bench~\cite{fevbench}, a standard TSFM benchmark, whose data may be in pretraining corpora, and add 32 synthetic tasks whose exact forecast is known (28 scored; four tasks built as contrast pairs are not scored in this version). The three sets are reported separately and never pooled. All questions and tolerances were committed before any model was scored, on a \emph{task card} per task that records the source and the documentation of every law.

\begin{figure*}[t]
  \centering
  \includegraphics[width=\textwidth]{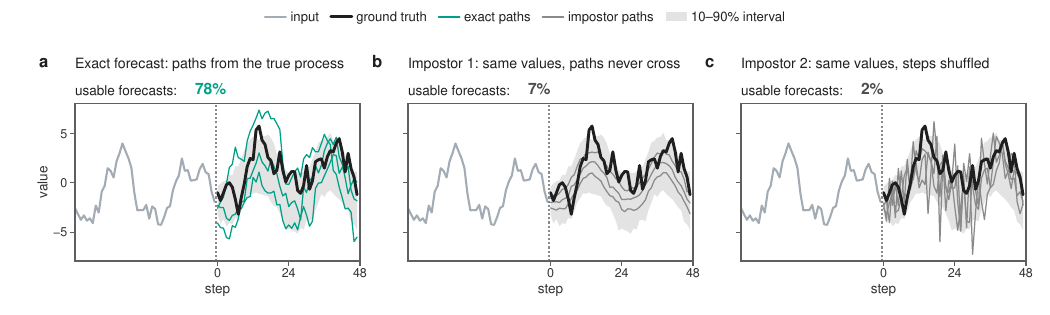}
  \caption{\textbf{Forecasts with identical WQL can differ greatly in how often they are usable.} One synthetic window (an autoregressive series with a daily cycle; constructed); three of 100 sample paths per forecast; dotted line: forecast start. Only how the values are joined into paths differs. Left: paths drawn from the true process (the exact forecast). Middle and right: \emph{impostors} built from exactly the same values at every step, hence the same 10--90\% interval and the same WQL, but with the paths rearranged: kept at the same rank at every step (middle) or reordered independently at each step (right). Usable: deployment success over all windows of the 28 synthetic tasks, not only the window shown; seasonal naive reaches 26\%. Details: Appendix~\ref{sec:validity}.}
  \label{fig:validity}
\end{figure*}

\paragraph{Questions that see what WQL cannot.} A question belongs in the benchmark only if it carries information WQL does not. On the synthetic tasks we compare the exact forecast with \emph{impostors}: forecasts with exactly the same distribution at every step, and hence the same WQL, but with their paths rearranged (Figure~\ref{fig:validity}). A kind of question is admitted only if the exact forecast passes it more often than every impostor, with a 95\% bootstrap interval of the difference above zero, on at least two processes. Decisions, realism, running totals and the three kinds of documented relation (identities, inequalities, relations across steps) pass this test (Appendix~\ref{sec:validity}). With every question in place, the exact forecast succeeds on 78\% of windows, while impostors with the same WQL succeed on 7\% and 2\%: deployment success sees what WQL cannot.

Table~\ref{tab:admission} lists every question we tested, including three that did not pass: how long the series stays above the threshold (reported, not required), relations to a covariate (not scored) and the time of the daily peak (not used).

\begin{table}[t]
\centering\small
\caption{Which questions separate the exact forecast from impostors with the same WQL, on the synthetic tasks: the number of random processes on which each question was tested and on which it separated them. \emph{Required}: must pass for a window to succeed. \emph{Reported}: shown, but not part of success.}
\label{tab:admission}
\setlength{\tabcolsep}{3pt}
\begin{tabular}{@{}l c c l@{}}
\toprule
Question & \multicolumn{2}{c}{processes} & used as\\
 & tested & separated & \\
\midrule
Decision: exceeds threshold & 7 & 4 & required\\
Realism: roughness, spike size & 7 & 7 & required (per task)\\
Relation: identity & 3 & 3 & required\\
Relation: inequality & 3 & 3 & required\\
Relation: across steps & 4 & 4 & required\\
Fact: running total & 3 & 3 & required\\
Fact: non-neg., whole, bounds & \multicolumn{2}{c}{not applicable$^{*}$} & required\\
Duration above threshold & 7 & 1--2$^{\dagger}$ & reported\\
Relation to a covariate & 3 & 0 & not scored\\
Time of the daily peak & 1 & 1$^{\ddagger}$ & not used\\
\bottomrule
\end{tabular}
\par\smallskip\raggedright\footnotesize
$^{*}$A fact that holds at each step cannot be broken by reordering steps, so the test does not apply; the exact forecast passes these facts on every window. $^{\dagger}$Over three seeds of the exact forecast. $^{\ddagger}$Tested on one process, at several cycle amplitudes; it separated only at the weakest, and one process cannot meet the two-process rule.
\end{table}

\paragraph{Turning quantiles into paths, and fixing laws.} Many TSFMs deliver only quantiles. Relations, decisions and realism need paths, so a fixed wrapper builds 100 paths whose values come from the forecast's quantiles and whose shape is borrowed from past stretches of the series (the Schaake method~\cite{clark2004schaake}). We score each system \emph{as delivered}, and after a fixed post-processor that rounds counts, clips to bounds, keeps totals non-decreasing and makes parts add up, using only the task card. We call the second condition \emph{after the law fix}. UseCast v1.1 reports both conditions as official scores. For quantile-only TSFMs the law fix is applied to their delivered quantiles; v1.0, fixed before any model was scored, applied it only to the wrapper's paths; we changed this after seeing the v1.0 results (Appendix~\ref{app:conditions}). It uses only the task card, never the ground truth, so any user can run it before deployment.

\paragraph{Design choices, and what is the model's fault.} The threshold (the recent 95th percentile), the 10-point realism margin and the 1.1 guard are our choices, fixed before any model was scored; a user with a different threshold may get different answers. Facts are judged on the values a system delivers, so a broken fact is the model's own. Sample-path TSFMs are judged on their own paths; only for quantile-only TSFMs do relations, decisions and realism depend on our wrapper. The wrapper caps them: on the synthetic tasks, the exact forecast reaches 78\% with its own paths but 54\% when reduced to nine quantiles and passed through the wrapper (\S\ref{sec:cases}). Seasonal naive passes the guard by construction; with climatology (a forecast drawn from all past values at the same point of the season) as the guard's reference instead, seasonal naive's success falls from 22\% to 14\%. More generally, varying the guard (1.0 to 1.25 times, or climatology) or the realism check's reference changes the success of every TSFM by at most 4 points on the 2026 tasks, while seasonal naive ranges from 14\% to 24\% (Table~\ref{tab:sens}); the paradox holds under each of these variants. Full specification: Appendix~\ref{app:spec}.

\section{Finding 1: Half the Error, Not More Usable as Delivered}
\label{sec:results}
\paragraph{Systems.} We evaluate eight TSFMs and three statistical models, with default settings, the longest input each supports (capped at 5{,}000 steps), and seed 0 (two more seeds: Appendix~\ref{app:seeds}); Chronos-2 also receives the covariates allowed on 14 of the 2026 tasks. \emph{Quantile-only TSFMs} deliver nine quantiles per step: Chronos-2~\cite{chronos2}, Chronos-Bolt~\cite{chronosbolt,ansari2024chronos}, TiRex~\cite{tirex}, TimesFM-2.5~\cite{timesfm25,das2024timesfm} and FlowState~\cite{flowstate}. \emph{Sample-path TSFMs} deliver 100 paths: Moirai-1.1~\cite{woo2024moirai}, Sundial~\cite{liu2025sundial} and Toto~\cite{cohen2025toto}. \emph{Statistical models}: seasonal naive, ETS and ARIMA. As a trivial reference we add the block bootstrap, which copies random past blocks of the series (Appendix~\ref{app:systems}).

\begin{table*}[t]
\centering\small
\setlength{\tabcolsep}{4pt}
\caption{\textbf{UseCast leaderboard: a low WQL does not mean a high deployment success, on any of the three task sets.} Rel.\ WQL: geometric mean over tasks of WQL divided by seasonal naive's (lower is better). Success (\%): mean over tasks of the share of windows that succeed (higher is better), \emph{as delivered} and \emph{after the law fix} (clip to bounds, round counts, monotone totals, reconcile parts; for quantile-only TSFMs applied to the delivered quantiles, the post-hoc form; \S\ref{sec:benchmark}). (\emph{k}): rank among the eleven systems. Bold: best; underlined: second. Block bootstrap: copies random past blocks of the series; last value: repeats the last observed value. References are not ranked or marked; blank: not computed (references are not post-processed; the exact forecast exists only on synthetic tasks). Bottom rows: share of system pairs, compared task by task, on which two measures pick different winners (pairs where neither measure ties; \S\ref{sec:results}). Task sets are never pooled; intervals in Appendix~\ref{app:extra}.}
\label{tab:leader}
\begin{tabular}{@{}l ccc ccc ccc@{}}
\toprule
 & \multicolumn{3}{c}{2026 tasks (54, fresh)} & \multicolumn{3}{c}{fev-bench tasks (100)} & \multicolumn{3}{c}{synthetic tasks (28)}\\
\cmidrule(lr){2-4}\cmidrule(lr){5-7}\cmidrule(lr){8-10}
System & rel.\ WQL & delivered & after fix & rel.\ WQL & delivered & after fix & rel.\ WQL & delivered & after fix\\
\midrule
\multicolumn{10}{@{}l}{\emph{Quantile-only TSFMs}}\\
Chronos-2 & \textbf{0.48}\,{\scriptsize(1)} & 18 & 34\,{\scriptsize(4)} & \textbf{0.52}\,{\scriptsize(1)} & \textbf{37} & \textbf{50}\,{\scriptsize(1)} & \textbf{0.49}\,{\scriptsize(1)} & 21 & 42\,{\scriptsize(6)}\\
Chronos-Bolt & 0.59\,{\scriptsize(7)} & 15 & \underline{37}\,{\scriptsize(2)} & 0.58\,{\scriptsize(5)} & 29 & 41\,{\scriptsize(4)} & 0.53\,{\scriptsize(5)} & \underline{26} & \underline{53}\,{\scriptsize(2)}\\
TiRex & \underline{0.49}\,{\scriptsize(2)} & 19 & \textbf{41}\,{\scriptsize(1)} & 0.56\,{\scriptsize(3)} & 34 & \underline{48}\,{\scriptsize(2)} & 0.51\,{\scriptsize(4)} & 22 & 48\,{\scriptsize(5)}\\
TimesFM-2.5 & 0.52\,{\scriptsize(4)} & \textbf{21} & 33\,{\scriptsize(5)} & \underline{0.52}\,{\scriptsize(2)} & \underline{35} & 45\,{\scriptsize(3)} & 0.51\,{\scriptsize(3)} & 21 & 48\,{\scriptsize(4)}\\
FlowState & 0.52\,{\scriptsize(3)} & 17 & 34\,{\scriptsize(3)} & 0.58\,{\scriptsize(4)} & 25 & 32\,{\scriptsize(6)} & 0.58\,{\scriptsize(8)} & 8 & 16\,{\scriptsize(8)}\\
\multicolumn{10}{@{}l}{\emph{Sample-path TSFMs}}\\
Moirai-1.1 & 0.60\,{\scriptsize(8)} & 0 & 7\,{\scriptsize(11)} & 0.64\,{\scriptsize(7)} & 6 & 18\,{\scriptsize(10)} & 0.55\,{\scriptsize(7)} & 0 & 7\,{\scriptsize(11)}\\
Sundial & 0.57\,{\scriptsize(6)} & 8 & 19\,{\scriptsize(7)} & 0.64\,{\scriptsize(8)} & 15 & 18\,{\scriptsize(11)} & 0.59\,{\scriptsize(9)} & 2 & 9\,{\scriptsize(9)}\\
Toto & 0.53\,{\scriptsize(5)} & 3 & 10\,{\scriptsize(10)} & 0.61\,{\scriptsize(6)} & 7 & 23\,{\scriptsize(9)} & \underline{0.51}\,{\scriptsize(2)} & 0 & 9\,{\scriptsize(10)}\\
\multicolumn{10}{@{}l}{\emph{Statistical models}}\\
Seasonal naive & 1.00\,{\scriptsize(10)} & \underline{21} & 22\,{\scriptsize(6)} & 1.00\,{\scriptsize(10)} & 29 & 29\,{\scriptsize(8)} & 1.00\,{\scriptsize(11)} & 26 & 31\,{\scriptsize(7)}\\
ETS & 3.06\,{\scriptsize(11)} & 5 & 14\,{\scriptsize(9)} & 1.01\,{\scriptsize(11)} & 15 & 30\,{\scriptsize(7)} & 0.74\,{\scriptsize(10)} & 24 & 49\,{\scriptsize(3)}\\
ARIMA & 0.79\,{\scriptsize(9)} & 6 & 17\,{\scriptsize(8)} & 0.79\,{\scriptsize(9)} & 19 & 35\,{\scriptsize(5)} & 0.55\,{\scriptsize(6)} & \textbf{29} & \textbf{61}\,{\scriptsize(1)}\\
\midrule
Block bootstrap (reference) & 1.09 & 30 &  & 1.03 & 31 &  & 0.93 & 40 & \\
Last value (reference) & 1.06 & 5 &  & 1.15 & 6 &  & 1.00 & 4 & \\
Exact forecast (reference) & & & & & & & -- & 78 & \\
\midrule
Different winners: WQL vs.\ success, as delivered & \multicolumn{3}{c}{\disagreeC} & \multicolumn{3}{c}{\disagreeB} & \multicolumn{3}{c}{\disagreeD}\\
Different winners: WQL vs.\ success, after fix & \multicolumn{3}{c}{\disagreePostC} & \multicolumn{3}{c}{\disagreePostB} & \multicolumn{3}{c}{\disagreePostD}\\
Different winners: WQL vs.\ MASE (reference) & \multicolumn{3}{c}{\disagreeMaseC} & \multicolumn{3}{c}{\disagreeMaseB} & \multicolumn{3}{c}{\disagreeMaseD}\\
\bottomrule
\end{tabular}
\end{table*}

\begin{figure*}[t]
  \centering
  \includegraphics[width=\textwidth]{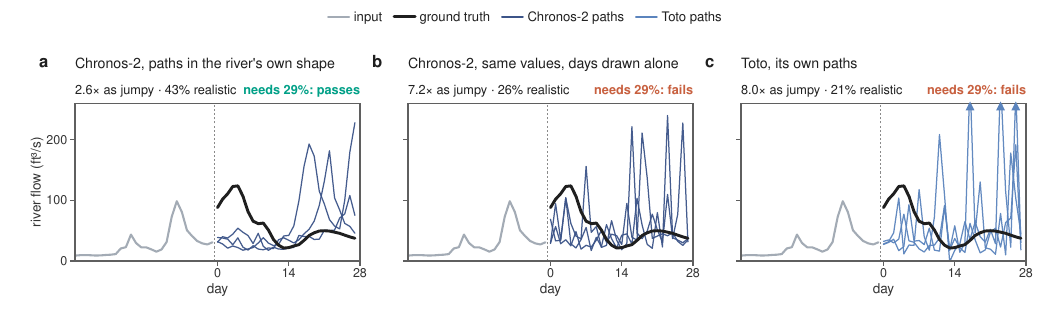}
  \caption{\textbf{The same per-step forecast gives realistic or far too jumpy paths, depending on how the paths are built.} A river gauge (2026 task 25, native data), one 28-day window; three of 100 sample paths per forecast; dotted line: forecast start. Left: Chronos-2's quantiles turned into paths by our Schaake wrapper, which takes each path's shape from a past stretch of the river. Middle: the same quantiles with each day drawn independently (``days drawn alone''). Right: Toto's own paths. Jumpy: median over paths of the mean day-to-day change, relative to the ground truth's, on this window. Realistic: share of the task's 20 windows whose paths are in band (\S\ref{sec:benchmark}); the realism check passes at 29\%, the ground truth's share (39\%) minus 10 points. Triangles: a path above 260, cut.}
  \label{fig:case-paths}
\end{figure*}

\paragraph{The paradox in numbers.} On the 2026 tasks every TSFM has about half the WQL of seasonal naive (0.48--0.59 times for the quantile-only TSFMs, 0.53--0.60 for the sample-path ones; Table~\ref{tab:leader}), and the quantile-only TSFMs beat it on WQL on \wqlBetterC{} of the \nTasksC{} tasks. Yet as delivered they succeed on 15--21\% of windows, against 21\% for seasonal naive and 30\% for the block bootstrap; task by task, they beat seasonal naive in success on only \succWinC{} tasks, lose on \succLossC, and tie on the rest, mostly with both at zero. (ETS's relative WQL of 3.06 comes from a few series on which it diverges.) The sample-path TSFMs do worse still: Moirai-1.1 succeeds on no window, because its paths fail the realism check on almost every task. Copying random past blocks of the series (block bootstrap) is usable on 30\%: its values come from the series itself, so they keep its laws and move like it. Only after the law fix does every quantile-only TSFM pass it (33--41\%). The same pattern holds on fev-bench and on the synthetic tasks (Table~\ref{tab:leader}). Two results do not depend on our wrapper at all. Facts are judged on the delivered values, and the quantile-only TSFMs keep every required fact on only 63--78\% of windows, against 95\% for seasonal naive. And the sample-path TSFMs, judged on their own paths, succeed on 0--8\%.

\begin{figure}[t]
  \centering
  \includegraphics[width=\columnwidth]{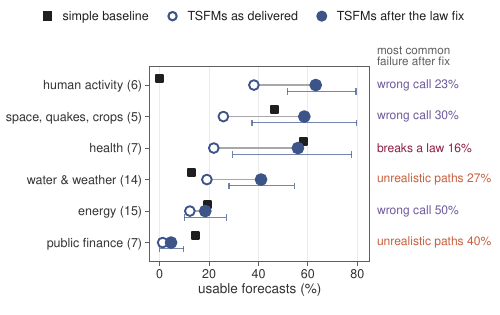}
  \caption{\textbf{After the law fix, TSFMs are far more usable than the simple baseline on human activity and weather, but not on energy and public finance.} 2026 tasks grouped by domain (number of tasks in brackets; native data). Usable: share of windows that succeed; simple baseline: seasonal naive, post-processed; TSFMs: mean over the five quantile-only TSFMs, as delivered and after rounding and clipping (post-hoc). Whiskers: 95\% interval for the TSFMs after the fix, from resampling the domain's tasks. Right: the TSFMs' most common first failure after the fix, as a share of all windows of the domain. Space, quakes, crops: geomagnetic storms, earthquakes, solar radio flux and crop progress. On health, TSFMs after the fix and the baseline are level.}
  \label{fig:domains}
\end{figure}

\paragraph{Where do TSFMs help?} Grouping the 2026 tasks by domain shows that the paradox is not a bias of the score towards copying the past (Figure~\ref{fig:domains}). On human activity (web traffic, transit, airport screenings, bicycles), seasonal naive succeeds on no window, mostly because its repeated season fails the realism check, while the TSFMs succeed on 38\% as delivered and 63\% after the law fix; on water and weather they reach 41\% against 13\%. On energy, the domain most TSFM papers report on, they stay at the baseline's level (18\% against 20\%), and on public finance below it; on half of the energy windows, the first failure is a wrong threshold call. Where TSFMs help is thus a property of the domain and of the question, which a single average of per-step error cannot show.

\paragraph{The leaderboard reorders.} Toto has the fifth-best WQL but the tenth-best success; seasonal naive has the tenth-best WQL but the second-best success as delivered. Compared task by task, WQL and success pick different winners on \disagreeC{} of the system pairs where neither measure ties (95\% interval from resampling tasks: 28--39\%), against \disagreeMaseC{} (7--9\%) for two per-step error measures, WQL and MASE. This is not noise: success compared with itself on two halves of the windows disagrees on only \splitTimeC{}, and proper scores of the whole path (energy and variogram scores) also disagree with success on \vsSuccC--\esSuccC{} of pairs (Appendix~\ref{app:ranking}).

\section{Finding 2: Three Gaps that Per-Step Error Cannot See}
\label{sec:cases}
\begin{figure}[t]
  \centering
  \includegraphics[width=\columnwidth]{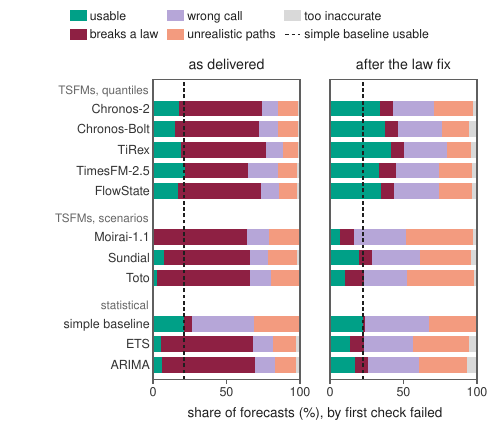}
  \caption{\textbf{As delivered, most failing windows break a documented law; after the law fix, most get an event wrong or have unrealistic paths.} 2026 tasks: for each system, the share of usable windows and, for the others, the first check that fails, checked in the order laws, threshold call, realism, accuracy. Left: as delivered; right: after the law fix. Dashed line: seasonal naive in the same condition. Values: Table~\ref{tab:taxonomy}.}
  \label{fig:layers}
\end{figure}

Why are forecasts with half the error not more usable? The first failing check of each window answers this (Figure~\ref{fig:teaser}b; per system: Figure~\ref{fig:layers}). It points to three gaps, which call for different remedies.

\begin{figure}[t]
  \centering
  \includegraphics[width=\columnwidth]{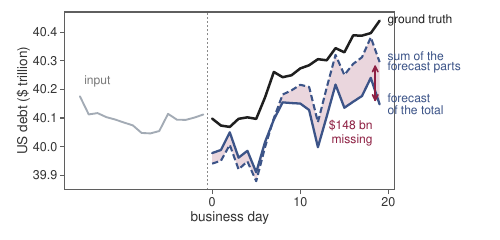}
  \caption{\textbf{A forecast whose parts do not add up to its total.} US national debt (2026 task 14, native data), one 20-business-day window: the published total equals debt held by the public plus intragovernmental holdings, to the penny. Dotted line: forecast start. Chronos-2's forecast medians of the total (solid) and of the two parts, summed (dashed), differ by up to \$148 billion; shaded: the difference. Rounding and clipping reconciles the parts with the total.}
  \label{fig:debt}
\end{figure}

\paragraph{Gap 1, laws: the most common failure, and cheap to close.}
For the quantile-only TSFMs on the 2026 tasks, a broken documented law (a fact or relation) is the first failure in 54\% of windows. Most are the simplest facts: counts delivered as fractions, lower quantiles below zero for quantities that cannot be negative, values outside their bounds, and running totals that fall, such as rain that has already fallen ``disappearing'' from a water-year total (Figure~\ref{fig:teaser}c). They say nothing about forecasting skill, but they decide whether the output can be used as it is. Relations break too. The US Treasury publishes the national debt as two parts and their total, and the parts add up to the penny; Chronos-2, forecasting each series, delivers a total that differs from the sum of its parts by up to \$148 billion: only 0.4\% of the total, but a statement that does not balance, and about three weeks of the debt's growth in 2026 (Figure~\ref{fig:debt}), and every quantile-only TSFM fails this identity on every window of the task. Rounding and clipping the delivered quantiles to the documented laws, the post-hoc step, roughly doubles their success, from 15--21\% to 33--41\%, against 22\% for post-processed seasonal naive; paired task by task, all five gain over seasonal naive, with intervals that exclude zero for three (Table~\ref{tab:main}). On the synthetic tasks the best of them reaches 53\%, the level the exact quantiles reach through the same wrapper (54\%).

\paragraph{Gap 2, paths: how they are built matters as much as the model.}
A forecast's sample paths are scenarios a user may simulate with, so they must move as the series does. On a river gauge (Figure~\ref{fig:case-paths}), Toto's forecast median is as accurate as Chronos-2's (mean absolute error 26.8 against 27.3 ft$^3$/s), yet its paths change from one day to the next eight times as much as the river does; it fails the realism check and succeeds on no window of the task. The same Chronos-2 quantiles drawn independently each day are almost as rough as Toto's paths, while our wrapper's paths are in band, and on this task Chronos-2 succeeds on 53\% of windows (post-hoc; 34\% averaged over all tasks). The problem lies in how the paths are built, not in the per-step forecast. Across the 2026 tasks, the sample-path TSFMs pass the realism check on 13--31\% of tasks with their own paths, and on 39--52\% when their forecasts are reduced to quantiles and rebuilt by the same wrapper, a check we added after the main results (Table~\ref{tab:wrap}). Conversely, on the synthetic tasks, giving the quantile-only TSFMs independent steps instead of the wrapper drops their success from 8--26\% to 1--2\% (Table~\ref{tab:prereg}).

\begin{table}[t]
\centering
\small
\setlength{\tabcolsep}{3pt}
\caption{2026 tasks: realism pass rate and deployment success when every TSFM is judged on paths from the same Schaake wrapper. For sample-path TSFMs, their 100 paths are first reduced to the same nine quantiles a quantile-only TSFM delivers (a check added after the main results). Success after post-processing; post-hoc version.}
\label{tab:wrap}
\begin{tabular}{@{}l cc cc@{}}
\toprule
 & \multicolumn{2}{c}{own paths} & \multicolumn{2}{c}{Schaake wrapper}\\
\cmidrule(lr){2-3}\cmidrule(lr){4-5}
System & realism & success & realism & success\\
\midrule
Chronos-2 & -- & -- & 0.52 & 0.34\\
Chronos-Bolt & -- & -- & 0.67 & 0.37\\
TiRex & -- & -- & 0.67 & 0.41\\
TimesFM-2.5 & -- & -- & 0.54 & 0.33\\
FlowState & -- & -- & 0.61 & 0.34\\
\midrule
Moirai-1.1 & 0.13 & 0.07 & 0.39 & 0.22\\
Sundial & 0.31 & 0.19 & 0.52 & 0.27\\
Toto & 0.17 & 0.10 & 0.50 & 0.29\\
\bottomrule
\end{tabular}
\end{table}

\paragraph{Gap 3, events: what fixing laws cannot fix.}
After the laws are fixed, a wrong threshold decision is the first failure in 28--31\% of windows, and unrealistic paths in 17--26\%. In two days of Great Britain's electricity demand (Figure~\ref{fig:teaser}e), Chronos-2's median has a 36\% lower mean absolute error than seasonal naive and follows the daily shape, yet 89\% of its paths exceed the recent peak, so it answers ``yes'' with confidence; demand stayed well below. We chose this window by a stated rule (error below seasonal naive's, at least 80\% of paths on the wrong side) and it is not typical: over this task Chronos-2 gets the threshold question right more often than seasonal naive does (73\% against 63\% of its threshold answers on this task). But across this task's 20 windows, Chronos-2's WQL is lower than seasonal naive's every time while at least one of its two threshold answers (demand and embedded wind) is wrong in 9. This gap remains open: on the synthetic tasks, even the exact quantiles, passed through our wrapper and post-processed, reach only 54\%, against 78\% for the exact paths, because whether a forecast crosses a threshold within the horizon depends on how its steps move together, which nine quantiles per step do not encode. Our post-processor does not close this gap; whether another can is open.

\section{Finding 3: Good for Which Use?}
\label{sec:decisions}
Murphy~\cite{murphy1993good} distinguished three things that make a forecast good: consistency (does it agree with what the forecaster knows), quality (does it match what happened) and value (what does it save a user who acts on it). Value depends on the action, and one forecast serves many. We price ten actions on the 2026 tasks, each taken from the 100 paths a system delivers (for quantile-only TSFMs, the paths our wrapper builds). Four concern \emph{amounts}: the order for the total over the horizon (at the median or the 90\% quantile of the paths' totals), storage for the largest cumulative excess over the recent mean, and reserve for the largest shortfall below it. Four concern the task's threshold (\S\ref{sec:benchmark}): the steps spent above it, alarms raised when more than 50\% or 10\% of paths cross it, and how early to be ready. Two concern \emph{extremes}: capacity for the peak and for the largest one-step change. Alarms are priced by the cost--loss model of weather forecasting, the others as quantiles of the paths by their pinball loss (Appendix~\ref{app:decisions}). We use the 46 tasks with a threshold question on which all 11 systems deliver finite paths (10{,}261 windows) and rank the systems by cost on each window. This analysis was added after the main results and is not pre-registered.

\begin{figure}[t]
  \centering
  \includegraphics[width=\columnwidth]{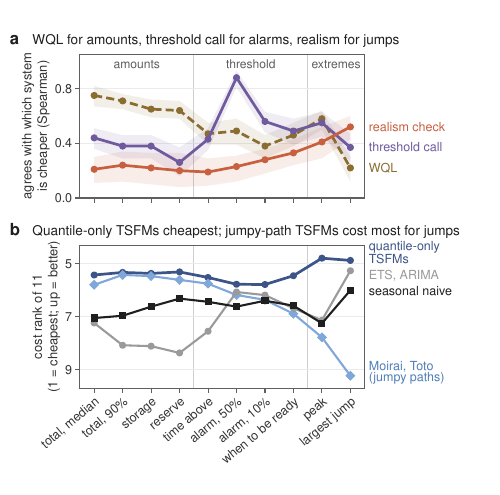}
  \caption{\textbf{What counts as a good forecast depends on its use.} Ten actions taken from the same forecasts on the 2026 tasks (\S\ref{sec:decisions}). (a) How well a measure agrees with which systems are cheaper: Spearman correlation, per task, between the measure and the systems' cost rank, with WQL negated so that higher is better, averaged over the 46 tasks (43 for the realism check, which must split the systems); x-axis as in (b); bands: 95\% intervals from resampling tasks. Threshold call: the share of a system's threshold answers that are right; realism check: pass or fail per task, so within a task it splits the systems into two groups (tasks where all systems pass or all fail are left out). (b) Cost rank among the 11 systems (1 = cheapest), averaged over windows and tasks, which pulls every system towards 6; lines average the systems named. Sundial (not shown) is close to the quantile-only TSFMs except for the largest jump (6.6).}
  \label{fig:decisions}
\end{figure}

\paragraph{TSFMs have value; hard constraints keep it from being used.} With paths built by our wrapper, every quantile-only TSFM costs less than seasonal naive on every action: 0.20--0.86 times its cost (geometric mean over tasks; Appendix~\ref{app:decisions}). Yet as delivered they are not more usable (\S\ref{sec:results}). The two views differ in part because a pinball cost trades errors off, whereas a downstream system rejects a negative solar output, a falling rain total or a debt whose parts do not add up (\$148 billion apart; Figure~\ref{fig:debt}). Success counts this rejection; the ten actions do not. Deployment success is a pass/fail filter for such constraints, not a cost estimate: as a guide to average cost, WQL beats it on nine of the ten actions (Table~\ref{tab:decisions}). In Murphy's terms, facts and relations are closest to consistency; WQL, the threshold call and the realism check about different aspects of quality; the ten actions about value. The value is real; UseCast shows what keeps it from being used.

\paragraph{Toto: fifth by WQL, flagged by the realism check.} WQL ranks Toto fifth of the 11 systems on the 2026 tasks (Table~\ref{tab:leader}; fourth on the 46 tasks priced here). Its paths, like Moirai's, move 8--9 times as much per step as the ground truth (Table~\ref{tab:pathbehaviour}). Summed over many steps, the jumps barely hurt amounts (rank 5.1--6.0, level with the quantile-only TSFMs). At the extremes it matters: in 92--93\% of their paths the largest one-step change (the \emph{largest jump}) exceeds the one that happened, and for the largest jump they are the two most expensive of the 11 systems (Toto 9.0, Moirai 9.4; Figure~\ref{fig:decisions}b). UseCast's realism check flags both: they fail it on 83--87\% of the 2026 tasks, against 33--48\% for the quantile-only TSFMs (Table~\ref{tab:wrap}). ETS and ARIMA show the opposite pattern (Figure~\ref{fig:decisions}b), though ETS's paths are also jumpy (Table~\ref{tab:pathbehaviour}).

\paragraph{Which measure to rank by depends on the use.} Figure~\ref{fig:decisions}a compares UseCast's checks with WQL; we paired checks with actions after seeing it, so this shows fit, not a test. For ordering amounts, WQL agrees best with which system is cheaper (Spearman 0.64--0.75), but it is weak for alarms and the largest jump. For the 10\% alarm, the threshold call (the share of right threshold answers) agrees with cost at 0.56 and WQL at 0.38; for the largest jump, the realism check at 0.52 and WQL at 0.22 (0.53 against 0.20 on the 43 tasks where the realism check splits the systems). Comparing two systems at a time: for both alarms, the one with the better threshold call is cheaper more often than the one with lower WQL; for the largest jump, the one that passes the realism check is. Both hold in all 24 analysis variants (Appendix~\ref{app:decisions}); for totals, storage and reserve, WQL is the better guide in at least 17 of 24. As expected, each measure does best on the action closest to it: the 50\% alarm uses nearly the threshold call's rule (0.88), and totals are priced by WQL's loss. The practical rule is: to order amounts, rank systems by WQL; to raise alarms, by the threshold call; to size capacity for the largest jump, by the realism check.

\section{Related Work}
\label{sec:related}
\paragraph{Forecasting benchmarks.} fev-bench~\cite{fevbench} and GIFT-Eval~\cite{gifteval} rank pretrained and statistical models by aggregate proper scores over large task sets. TIME~\cite{qiao2026time} and TempusBench~\cite{goktas2026tempusbench} collect fresh data so that zero-shot TSFMs are not tested on their pretraining data, but still score per-step error. Our 2026 windows serve the same purpose; what we change is the score.

\paragraph{Beyond accuracy.} Weather forecasting has long separated a forecast's quality from its value to a user who acts on it~\cite{murphy1993good}; deployment success asks whether a forecast can be used at all, without a cost model, as success rate does in agent benchmarks~\cite{jimenez2024swebench,yao2024taubench}; Section~\ref{sec:decisions} prices ten actions to look at value directly. TSAIA~\cite{tsaia} scores constrained forecasts by pass/fail, and CiK~\cite{cik} penalizes sample paths that violate constraints stated in the context. Several works report that rankings change once a property other than accuracy is scored, such as calibration~\cite{adler2025calibration}, structural response~\cite{cafe}, service level~\cite{chin2026accuracy} or the utility of a forecast inside a fixed decision rule~\cite{kim2026failclosed}. On synthetic tests, Chronos-2, Moirai and Toto smooth their paths~\cite{ghoroghchian2026foundations}. We start instead from the documented meaning of each data source, and test each question against impostors before using it (Table~\ref{tab:capability}).

\paragraph{Joint structure of forecasts.} Proper scores of the whole path exist~\cite{gneiting2007scoring}, but the energy score is largely insensitive to how an ensemble's steps move together~\cite{howard2026ensembles}; holding per-step distributions fixed to isolate dependence has been used to couple frozen TSFM forecasts~\cite{choi2026interweaving}. We use the same idea to decide which questions about the joint path to admit.

\section{Conclusion}
\label{sec:conclusion}
Time series foundation models halve the per-step error of seasonal naive and, with paths built from the series, cost less to act on, yet as delivered on fresh 2026 data they are not more usable. UseCast, which asks each forecast the questions its users would ask, shows why: forecasts break the laws their data obey, their sample paths do not move like the series, and they get the events users act on wrong. Three changes follow. Deliver forecasts that obey the documented laws: this costs nothing at inference and doubles usable windows. Build sample paths from the series' own shape, rather than trusting a model's paths to be realistic. And report deployment success and each of its checks next to WQL, with the post-processing and path construction used: success and WQL pick different winners on a third of system pairs, and which measure picks the cheapest system depends on the use (\S\ref{sec:decisions}). Wrong calls on events, the gap our post-processing does not close, are where better models are needed.

\paragraph{Limitations.} Pass/fail discards confidence: a decision answered with 51\% of paths counts as one answered with 99\%. Quantile-only systems are judged on paths our wrapper builds (Table~\ref{tab:wrap}). Two more seeds move success by at most 6 points (Appendix~\ref{app:seeds}). We test default settings, without fine-tuned TSFMs or agents; and the action costs of Section~\ref{sec:decisions} are post hoc. Further limitations: Appendix~\ref{app:extra}.

\bibliographystyle{ACM-Reference-Format}
\bibliography{refs}

\appendix
\section{Full Benchmark Specification}
\label{app:spec}
This appendix gives the complete definitions behind the summary in \S\ref{sec:benchmark}.

\subsection{Definitions}
A \emph{task} is a set of series with a sampling frequency, a forecast horizon and a list of evaluation periods. A \emph{series} is one item of a task, such as one river gauge or one region; it may have several \emph{target variables}, such as total load and load by fuel. A \emph{window} is one series, with all its targets, over one evaluation period; it is the object that succeeds or fails. A \emph{system} is anything that returns, for each window, 100 sample paths or a set of quantiles: a TSFM, a statistical model, a model followed by post-processing, or an agent. It receives only the input series (values, timestamps and allowed covariates), the frequency, the horizon and the target names; the questions are hidden.

\paragraph{Questions.} A \emph{question} is a fixed rule that computes an answer from a sequence of values. We apply it to the ground truth and to the forecast, and the forecast's answer passes or fails. There are four kinds (Table~\ref{tab:questions}, \S\ref{sec:benchmark}). For facts, every delivered value must satisfy the fact; for relations, every sample path must. For a decision, the forecast answers ``yes'' if at least half of its paths exceed the threshold, the answer most likely to be right if the paths are taken at face value. For realism, we compute on each path its \emph{roughness}, the mean absolute change from one step to the next, and its \emph{spike size}, the path's maximum minus its median, divided by the mean absolute step change of the recent input; the forecast's value is the median over its 100 paths.

\paragraph{Deployment success.}
A window \emph{succeeds} if every required fact, relation and decision question passes, and if its WQL is at most 1.1 times that of seasonal naive on the same window (the \emph{accuracy guard}). The guard keeps a forecast that answers every question but is far from the ground truth from counting; it is a floor, not a test of skill. Realism is judged per task, because it describes behaviour over many windows. For each window, the \emph{band} is the 5th to 95th percentile of roughness (and, separately, of spike size) over all stretches of the recent input as long as the horizon; the \emph{reference rate} is the share of the task's windows on which the ground truth is in band. A system fails the \emph{realism gate} if, for roughness or spike size, its share of windows in band is more than 0.10 below the reference rate; it then fails every window of the task. The gate is lenient: it catches paths far rougher or spikier than its own input. A system's \emph{deployment success} is the share of its windows that succeed, averaged over tasks with equal weight, with a 95\% interval from resampling tasks. For each failed window we record the first check that fails, in the order fact, relation, decision, realism, accuracy guard.

\begin{quote}
\emph{Problem 1.} \textbf{Given} a task set with pre-registered questions and a system, \textbf{find} for every window whether the system's forecast passes each required question, the realism gate and the accuracy guard, and \textbf{report} its deployment success, its WQL and the first failing check of every failed window.
\end{quote}

\subsection{Fresh tasks}
\begin{itemize}
  \item \textbf{2026 tasks (new, real data).} 55 tasks built from public data, chosen because their publishers document what the numbers mean: grid balances and generation by fuel, river flow, snowpack and reservoirs, weather stations, hospital and disease counts, central-bank and treasury statements, traffic counters. Every evaluation window lies in 2026, after the release of every model we test (Appendix~\ref{app:systems}). Most tasks have 20 evaluation periods (1{,}079 over the 54 scored tasks), spread through the year; in 35 tasks consecutive windows overlap, so our intervals resample tasks, not windows. The ground truth is downloaded at least 7 days after each window, and revised sources are downloaded again and compared before scoring (Table~\ref{tab:tasksC}).
  \item \textbf{fev-bench tasks (existing, real data).} The 100 fev-bench tasks~\cite{fevbench} with their official windows, annotated with questions. Their data predate the models and may be part of the pretraining corpora.
  \item \textbf{Synthetic tasks.} 32 tasks drawn from random processes whose exact forecast can be computed: autoregressive, regime-switching, jump and volatility processes; log-normal, zero-inflated and bounded series; cumulative totals, hierarchies and stock--flow systems; and series with covariates. 28 are scored; 4 \emph{contrast pairs} (two series whose futures differ only through a small cue in the input) are not scored in this version. The synthetic tasks give a reference level for success and test questions that public data cannot.
\end{itemize}

\subsection{Questions fixed in advance and validated}
Each task's questions, tolerances and pass rules were committed to the benchmark repository before any model was scored (\emph{pre-registered}), on a \emph{task card} that also records the data source and the documentation of every relation. Tolerances come from data before 2026 or from documented limits, and a relation is used only if the publisher's documentation states it. A decision is not asked if its answer was almost always the same before the evaluation period (``yes'' in fewer than 5\% or more than 95\% of the 2025 windows and of the windows just before 2026). A fact or relation is not asked on a window where the ground truth itself breaks it, so that errors in published data never fail a system. One 2026 task (task 11) has no question left and is not scored.

\paragraph{Validation with impostors.} A question belongs in the benchmark only if it carries information that WQL does not. On the synthetic tasks, where sample paths can be drawn from the true predictive distribution (the \emph{exact forecast}), we compare the exact forecast with \emph{impostors}: forecasts with exactly the same distribution at every step, and therefore exactly the same WQL, but different paths. We build three: the exact paths with values reordered independently at each step (step-shuffled); paths that keep the same rank at every step (rank-locked); and paths whose ranks follow an autoregressive process (a Gaussian copula with correlation 0.5 between steps). A kind of question is \emph{admitted} if the exact forecast passes it significantly more often than every impostor (95\% bootstrap interval of the difference above zero) on at least two of the synthetic processes that include it. Facts that hold at each step cannot be tested this way, because reordering steps never breaks them; they are required because a forecast that breaks them cannot be used as delivered.

\subsection{Paths from quantiles, and two scores}
Many TSFMs deliver nine quantiles at each step, not sample paths. Facts are judged on the delivered quantiles; relations, decisions and realism need paths, so a fixed wrapper turns the quantiles into 100 paths. Its default form is the Schaake wrapper~\cite{clark2004schaake}: path $k$ borrows its \emph{shape} from a past stretch $k$ of the series and its \emph{values} from the forecast, taking at step $t$ the forecast quantile at the rank that stretch $k$ holds among the 100 stretches at step $t$ (the quantile function is interpolated linearly between the nine levels and extended to the 0.01 and 0.99 levels). The paths thus have the forecast's per-step distributions and the series' own step-to-step dependence. Two other forms are reported: independent ranks at each step, and the same rank at all steps.

We score every system \emph{as delivered}, and after a fixed \emph{post-processor} that clips values to their bounds, rounds whole-number series, makes running totals non-decreasing and makes parts add up to their totals, using only the task card, never the ground truth. Under the pre-registered rule, facts of quantile-only systems are judged on the delivered quantiles, so post-processing changes only their wrapper paths. After seeing that facts dominate their failures, we also applied the post-processor to the delivered quantiles; we call this version \emph{post-hoc} and report it separately (Appendix~\ref{app:conditions}).

\paragraph{Reference choices.} Seasonal naive is a weak yardstick for a win (Appendix~\ref{app:motivation}) but a reasonable floor for the guard. With climatology as the guard's reference instead, seasonal naive falls from 0.22 to 0.14 on the 2026 tasks (post-processed), while no TSFM changes by more than 0.02 (Appendix~\ref{app:sens}). The realism gate's reference rate uses the evaluation windows, a choice made while validating the scorer and before any model was scored: with the rate from earlier windows, the ground truth itself failed the gate on 10 of the 55 2026 tasks, because behaviour shifted between 2025 and 2026.

\section{Validity of the Questions}
\label{sec:validity}
On the synthetic tasks, each kind of question is compared between the exact forecast and impostors with the same WQL (\S\ref{sec:benchmark}).

\paragraph{Result.} Decisions, realism, running totals and the three kinds of relation are admitted (Table~\ref{tab:admission}). Facts that hold at each step (non-negative, whole, within bounds) cannot be tested this way, because reordering steps never breaks them; they are required because a forecast that breaks them cannot be used as delivered. Three questions a user would plausibly ask are not part of success. The time of the next day's daily peak is not used: it separated only at the weakest cycle amplitude, on one process; the exact forecast and the step-shuffled impostor both place it within two steps of the ground truth about 74\% of the time. How long the series stays above the threshold separated the forecasts on only one or two processes, depending on the seed, short of our two-process rule; relations to a covariate separated on none. Duration is recorded but not required; the covariate relation is not scored.

\paragraph{Reference forecasts.} Figure~\ref{fig:validity} shows the exact forecast and the impostors; Table~\ref{tab:phased} lists all forecasts that are not models. The exact forecast succeeds on 0.78 of windows, not 1, because a decision is a bet: when only a quarter of the exact paths exceed the threshold, the best answer is ``no'', and it is wrong whenever the unlikely outcome happens. The rank-locked and step-shuffled impostors, with the same WQL, succeed on 0.07 and 0.02. Two further references matter for the results (Table~\ref{tab:phased}). A \emph{Gaussian approximation}, a forecast with the exact mean, variance and step-to-step correlation but normal errors, reaches 0.33, because it produces negative values and broken totals; post-processing raises it to 0.73. The exact quantiles, turned into paths by our wrapper like a quantile-only model, reach 0.54 after post-processing: quantiles alone do not carry all the dependence between steps that relations and decisions need, so 0.54 is the reference level for post-processed quantile-only models.

\section{Ranking Analysis}
\label{app:ranking}
To count how often WQL and deployment success disagree, we compare every pair of systems on every task (a \emph{pair} is two systems on one task) and keep the pairs where neither measure is tied (a tie is an exactly equal value). On the 2026 tasks, of the 2{,}822 pairs for which both systems have a WQL (a few series have no valid ground truth for it), this keeps 1{,}200 as delivered and 1{,}563 after post-processing; 96--99\% of the dropped pairs are pairs in which neither system succeeds on any window of the task. Counted over all 2{,}822 pairs, WQL and success therefore pick different winners on 14\% as delivered and 17\% after post-processing; the shares in Table~\ref{tab:disagree} are over the pairs that both measures can rank. Table~\ref{tab:disagree} gives the share of pairs where the two measures pick different winners. As a reference, it also gives the same share for WQL against a second per-step error measure, MASE (mean absolute error of the median, scaled by the series' seasonal error).

\emph{Where the disagreement comes from.} Three controls rule out simple causes. Scoring only the threshold decision, which no fact affects and which is rarely tied (2{,}260 pairs), WQL and decisions still disagree on \decOnlyC{}. Building every system's paths with the same wrapper, WQL and success disagree on \sameWrapC{} as delivered and \sameWrapPostC{} post-hoc. And on the same kept pairs, WQL and MASE disagree on only \maseSamePairsC.

\emph{Scores of the whole path.} A proper score of the whole path might already see what success sees. On exactly the judged paths, the energy score ranks systems almost like WQL (\wqlEsC{} disagreement) and disagrees with success on \esSuccC; the variogram score (order 0.5), more sensitive to how steps move together, disagrees with WQL on \wqlVsC{} and with success on \vsSuccC. Success ranks systems differently from both kinds of error score.

\emph{A floor effect.} As delivered, 71\% of (system, task) cells have zero success, and on 11 of the 54 tasks no system succeeds on any window (61\% and 5 tasks post-hoc). On these tasks success cannot rank systems; the per-question pass rates, released with the benchmark, still can.

\emph{Noise.} A pass/fail score over about 20 windows per task could disagree with WQL just from noise. We therefore compare success with itself on two halves of each task's windows, an earlier and a later half with overlapping windows removed, using the same tie rule. The halves pick different winners on \splitTimeC{} of pairs as delivered and \splitTimePostC{} post-hoc, far below the disagreement between WQL and success. This shows that the two measures rank systems differently on real data, not which ranking a user should prefer; the synthetic tasks, where the exact forecast is known, address that (\S\ref{sec:validity}).

\begin{table}[t]
\centering\small
\caption{Share of system pairs, compared task by task, for which two measures pick different winners (pairs where either measure ties are left out). Decisions only: share of windows whose threshold decision is right, as delivered. Noise rows compare success with itself on two halves of the windows, as delivered, with the same tie rule; the earlier/later split drops overlapping windows and needs window dates, so it is computed for the 2026 tasks only. Same wrapper: sample-path TSFMs also passed through the Schaake wrapper (as delivered; 2026 only). Energy and variogram scores: computed on the judged paths, as delivered, 2026 only. fev: fev-bench; synth.: synthetic tasks.}
\label{tab:disagree}
\setlength{\tabcolsep}{4pt}
\begin{tabular}{@{}l ccc@{}}
\toprule
Measures compared & 2026 & fev & synth.\\
\midrule
WQL vs.\ success, as delivered & \disagreeC & \disagreeB & \disagreeD\\
WQL vs.\ success, post-hoc & \disagreePostC & \disagreePostB & \disagreePostD\\
WQL vs.\ decisions only & \decOnlyC & \decOnlyB & \decOnlyD\\
WQL vs.\ success, same wrapper & \sameWrapC & -- & --\\
WQL vs.\ MASE (reference) & \disagreeMaseC & \disagreeMaseB & \disagreeMaseD\\
Energy score vs.\ success & \esSuccC & -- & --\\
Variogram score vs.\ success & \vsSuccC & -- & --\\
\midrule
Noise: earlier vs.\ later & \splitTimeC{} (\splitTimePostC{} post-hoc) & -- & --\\
Noise: odd vs.\ even windows & \splitC & \splitB & \splitD\\
\bottomrule
\end{tabular}
\end{table}

\paragraph{Trivial forecasters are strong.} Copying random past blocks of the series (block bootstrap) succeeds on 0.30 of 2026 windows as delivered, more than any TSFM as delivered. The quantile-only TSFMs exceed it only post-hoc (0.33--0.41); we did not post-process the block bootstrap.

\section{Costs of ten actions}
\label{app:decisions}
\paragraph{Actions} For a window with ground truth $y_{1..H}$, threshold $\theta$ (the task's threshold question), recent mean $m$ (mean of the last $H$ input values) and last input value $x_0$, each system's 100 paths give a distribution of each quantity below; the action is a quantile of that distribution, and its cost is the pinball loss $\rho_\tau$ of the realized quantity. Total: $\sum_t y_t$, $\tau\in\{0.5,0.9\}$. Storage: $\max(0,\max_t \sum_{s\le t}(y_s-m))$, $\tau=0.9$; reserve: the same with $m-y_s$. Time above: $\#\{t: y_t>\theta\}$, $\tau=0.9$. When to be ready: first $t$ with $y_t>\theta$ ($H{+}1$ if none), decided at the 10\% quantile, $\tau=0.1$ (being late is costly). Peak: $\max_t y_t$, $\tau=0.9$. Largest jump: $\max_t |y_t-y_{t-1}|$ with $y_0=x_0$, $\tau=0.9$. Alarm at level $a\in\{0.1,0.5\}$: act if the share of paths exceeding $\theta$ at some step is above $a$; cost $a$ if acting, 1 if not acting and the event (some $y_t>\theta$) happens, 0 otherwise. We keep windows whose ground truth, last $H$ inputs and all 11 systems' paths are finite: 10{,}261 on 46 tasks. Time above the threshold failed admission as a \emph{question} (Table~\ref{tab:admission}) because it separated the exact forecast from impostors on too few processes; as an action it is priced on the ground truth and needs no admission.

\paragraph{Analysis variants} We fixed this grid before computing any cell of it, after the main results (so it is not pre-registered). Cost per task and system: the mean cost divided by seasonal naive's, the mean of cost divided by the mean absolute recent input (scale-free per series), or the mean rank of the system's cost among the 11 systems per window; each with the mean or the median over windows. Systems: all 11, or the 8 TSFMs. Success: as delivered, or after the law fix (the paths used for the actions stay as delivered). That gives 24 variants per action. In each, for every task and every pair of systems with different cost, success and WQL, we record whether the system with higher success, and the one with lower WQL, is the cheaper one.

\begin{table}[h]
\caption{How often the system with higher success, minus how often the system with lower WQL, is the cheaper of two (positive: success predicts cost better). All 11 systems, success as delivered; brackets: 95\% intervals from resampling tasks. Last column: variants (of 24) in which success predicts better.}
\label{tab:decisions}
\small
\begin{tabular}{@{}lccc@{}}
\toprule
Action & average cost & how often cheaper & variants\\
\midrule
total, median & $-0.19$ [$-0.26,-0.13$] & $-0.15$ [$-0.22,-0.10$] & 0\\
total, 90\% & $-0.17$ [$-0.24,-0.11$] & $-0.09$ [$-0.16,-0.04$] & 1\\
storage & $-0.15$ [$-0.22,-0.08$] & $-0.07$ [$-0.13,-0.01$] & 7\\
reserve & $-0.16$ [$-0.23,-0.10$] & $-0.12$ [$-0.18,-0.05$] & 2\\
time above & $-0.13$ [$-0.19,-0.07$] & $-0.00$ [$-0.06,\phantom{-}0.06$] & 11\\
alarm, 50\% & $-0.04$ [$-0.11,\phantom{-}0.02$] & $-0.04$ [$-0.11,\phantom{-}0.03$] & 14\\
alarm, 10\% & $-0.16$ [$-0.24,-0.10$] & $\phantom{-}0.06$ [$-0.02,\phantom{-}0.13$] & 15\\
when to be ready & $-0.17$ [$-0.24,-0.10$] & $\phantom{-}0.04$ [$-0.02,\phantom{-}0.09$] & 16\\
peak & $-0.08$ [$-0.15,-0.03$] & $\phantom{-}0.03$ [$-0.05,\phantom{-}0.10$] & 16\\
largest jump & $\phantom{-}0.09$ [$\phantom{-}0.01,\phantom{-}0.15$] & $\phantom{-}0.16$ [$\phantom{-}0.09,\phantom{-}0.22$] & 24\\
\bottomrule
\end{tabular}
\end{table}

``How often cheaper'' ranks the systems on each window and averages the ranks, as in Figure~\ref{fig:decisions}. Average cost is driven by a few large misses. WQL, an average error size, tracks them. Counting in how many windows a system is the cheaper one is closer to how success counts usable windows. Restricting to the 8 TSFMs, or using success after the law fix, moves most rows towards success; with the 8 TSFMs, the 50\% alarm row becomes $+0.03$ to $+0.07$.

\begin{table}[h]
\caption{How each system's paths behave on the 46 tasks (means over tasks). Jumpiness: mean absolute one-step change of the paths divided by that of the ground truth (median over windows). Larger jump: share of paths whose largest one-step change exceeds the realized one. Alarm: share of windows on which more than 50\% of paths exceed the threshold; the event happens on 56\%.}
\label{tab:pathbehaviour}
\small
\begin{tabular}{@{}lccc@{}}
\toprule
System & jumpiness & larger jump & alarm\\
\midrule
Chronos-2, TiRex, TimesFM-2.5, Chronos-Bolt & 1.4--1.7 & 58--63\% & 62--67\%\\
FlowState & 1.4 & 47\% & 52\%\\
Moirai-1.1 & 8.8 & 93\% & 86\%\\
Toto & 8.4 & 92\% & 81\%\\
Sundial & 1.0 & 21\% & 43\%\\
ETS & 7.1 & 57\% & 61\%\\
ARIMA & 3.2 & 58\% & 65\%\\
seasonal naive & 1.1 & 46\% & 37\%\\
\bottomrule
\end{tabular}
\end{table}
ETS is jumpy on the median window yet cheap for the largest jump, so jumpiness explains the two TSFMs at the expensive end, not every system.

\paragraph{Single checks against WQL} Over the same 24 variants, the system with the higher threshold-call pass rate is the cheaper one more often than the system with the lower WQL for the 10\% and 50\% alarms, and for a 25\% alarm not used in the main text, in 24 of 24 variants each (median difference $+0.09$, $+0.11$, $+0.22$), for when to be ready in 22 and for the peak in 19. The realism check is pass/fail per task, so pairs of systems that both pass or both fail are left out; the system that passes it is the cheaper one more often for the largest jump in 24 of 24 (median $+0.21$). WQL is ahead of both checks for the two totals, storage and reserve in at least 17 of 24 variants each.

Counted window by window, success instead ties with or beats WQL for the alarms, readiness and the peak in 14--16 of the 24 variants. Table~\ref{tab:costratio} gives, for each action, the quantile-only TSFMs' mean cost relative to seasonal naive's (geometric mean over the 46 tasks; quantile-only systems with paths from our wrapper).

\begin{table}[h]
\caption{Mean cost of the five quantile-only TSFMs relative to seasonal naive (range over the five), per action.}
\label{tab:costratio}
\small
\begin{tabular}{@{}lc@{\hspace{1.2em}}lc@{}}
\toprule
Action & ratio & Action & ratio\\
\midrule
total, median & 0.56--0.71 & alarm, 50\% & 0.81--0.86\\
total, 90\% & 0.33--0.44 & alarm, 10\% & 0.32--0.43\\
storage & 0.38--0.50 & when to be ready & 0.20--0.31\\
reserve & 0.48--0.70 & peak & 0.26--0.38\\
time above & 0.32--0.43 & largest jump & 0.51--0.64\\
\bottomrule
\end{tabular}
\end{table} The block bootstrap is not priced, because it was not run through this analysis.

\section{Additional Results and Limitations}
\label{app:extra}

\begin{figure}[h]
  \centering
  \includegraphics[width=\columnwidth]{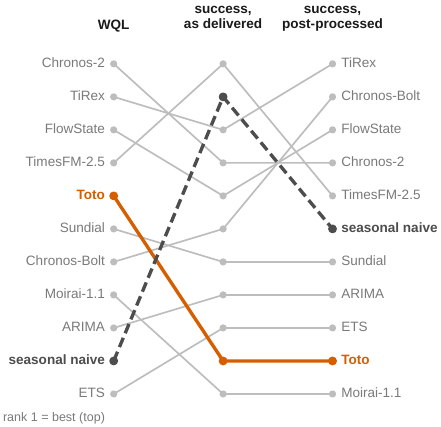}
  \caption{\textbf{WQL and deployment success rank the systems differently.} 2026 tasks: rank of each system by WQL (left), by deployment success as delivered (middle), and by deployment success after post-processing (right; post-hoc version for quantile-only systems). Highlighted: Toto (fifth by WQL, tenth by success) and seasonal naive (tenth by WQL, second by success as delivered). Several systems differ by less than 0.02 in success, so neighbouring ranks are often close.}
  \label{fig:rank}
\end{figure}
\begin{table}[t]
\centering
\small
\setlength{\tabcolsep}{2pt}
\caption{2026 tasks (54 scored): deployment success (share of successful windows, mean over tasks; 95\% task-bootstrap interval) as delivered and post-processed, in the pre-registered and post-hoc forms (Appendix~\ref{app:conditions}; post-hoc applies only to quantile-only systems). Gain: post-processed success (post-hoc form where it exists) minus that of post-processed seasonal naive, mean over tasks with a paired task-bootstrap interval; the gain is computed from unrounded success values. Rel.\ WQL: geometric mean over tasks of WQL divided by that of seasonal naive. Other task sets: Table~\ref{tab:mainall}.}
\label{tab:main}
\begin{tabular}{@{}l c c c c c@{}}
\toprule
 & as & \multicolumn{2}{c}{post-processed} & & rel.\\
\cmidrule(lr){3-4}
System & delivered & pre-reg. & post-hoc & gain & WQL\\
\midrule
\multicolumn{6}{@{}l}{\emph{Quantile-only TSFMs}}\\
Chronos-2 & 0.18 {\scriptsize[0.10, 0.26]} & 0.17 & 0.34 & +0.12 {\scriptsize[+0.00, +0.24]} & 0.48\\
Chronos-Bolt & 0.15 {\scriptsize[0.09, 0.21]} & 0.20 & 0.37 & +0.15 {\scriptsize[+0.02, +0.26]} & 0.59\\
TiRex & 0.19 {\scriptsize[0.11, 0.28]} & 0.22 & 0.41 & +0.19 {\scriptsize[+0.07, +0.31]} & 0.49\\
TimesFM-2.5 & 0.21 {\scriptsize[0.13, 0.30]} & 0.22 & 0.33 & +0.11 {\scriptsize[-0.01, +0.23]} & 0.52\\
FlowState & 0.17 {\scriptsize[0.10, 0.24]} & 0.20 & 0.34 & +0.12 {\scriptsize[+0.01, +0.22]} & 0.52\\
\multicolumn{6}{@{}l}{\emph{Sample-path TSFMs}}\\
Moirai-1.1 & 0.00 {\scriptsize[0.00, 0.00]} & 0.07 &  & -0.16 {\scriptsize[-0.24, -0.08]} & 0.60\\
Sundial & 0.08 {\scriptsize[0.03, 0.13]} & 0.19 &  & -0.03 {\scriptsize[-0.15, +0.09]} & 0.57\\
Toto & 0.03 {\scriptsize[0.00, 0.06]} & 0.10 &  & -0.12 {\scriptsize[-0.21, -0.03]} & 0.53\\
\multicolumn{6}{@{}l}{\emph{Statistical}}\\
Seasonal naive & 0.21 {\scriptsize[0.13, 0.30]} & 0.22 &  &  & 1.00\\
ETS & 0.05 {\scriptsize[0.01, 0.10]} & 0.14 &  & -0.09 {\scriptsize[-0.18, +0.00]} & 3.06\\
ARIMA & 0.06 {\scriptsize[0.02, 0.11]} & 0.17 &  & -0.06 {\scriptsize[-0.15, +0.04]} & 0.79\\
\midrule
Block bootstrap & 0.30 {\scriptsize[0.23, 0.38]} & & & & 1.09\\
\bottomrule
\end{tabular}
\end{table}

\paragraph{fev-bench and the 2026 tasks.} As delivered, all but one quantile-only TSFM are at or above seasonal naive on fev-bench (\tsfmRawB{} against \snaiveB) and around it on the 2026 tasks (\tsfmRawC{} against \snaiveC). The two task sets differ in sources and questions, so this gap cannot be attributed to the models having seen fev-bench data; we report it as an observation.

\paragraph{Further limitations.}
\begin{itemize}
  \item \textbf{Tolerances and thresholds are choices.} They are fixed on the task cards from earlier data (2025 for tasks 1--6, all data before 2026 for the others), from documented limits, or, for fev-bench identities, from the stored decimal precision. The accuracy guard and the realism gate are varied in Appendix~\ref{app:sens}; per-question tolerances are not varied in this version.
  \item \textbf{One failing path fails a fact or relation.} The scorer also records the share of violating paths.
  \item \textbf{Coverage.} Public data with documented relations come mostly from energy, hydrology, weather, health and public finance. The synthetic tasks are never used to claim how often a failure occurs in practice.
  \item \textbf{Revisions.} Some sources revise published values. The ground truth snapshot was taken at least 7 days after each window; downloading it again one day after the snapshot left every scored value of 47 of 51 tasks unchanged. Four tasks changed through late reports and resubmissions (FluNet, two EIA-930 tasks and ERVISS), with 188 series-windows moving by more than a tolerance. We score the snapshot.
  \item \textbf{The ground truth decides which questions are asked.} A fact or relation is skipped on a window where the ground truth itself breaks it. The rule is the same for every system, but the set of questions depends on the realized data.
  \item \textbf{Task counts.} The 2026 set has 55 tasks; one (task 11) has no question left and is not scored, so results cover 54 tasks. For the revision check above, 51 of the 55 were downloaded again.
\end{itemize}

\section{The 2026 Tasks}
Each task comes with a card that records the source and licence, the documentation line that states every relation, the tolerance of every question (from data before 2026 or a documented limit), the publication lag, the revision policy, and the checks run on the ground truth before the windows were frozen. Table~\ref{tab:tasksC} summarises the 55 cards.
\begin{table*}[p]
\centering
\scriptsize
\caption{The 55 tasks of the 2026 set: data source, sampling frequency, horizon $H$ (steps), number of evaluation windows, number of target variables per series, and the required questions. Task IDs 18 and 23 are unused.}\label{tab:tasksC}
\begin{tabular}{@{}l p{6.8cm} l r r r p{5.2cm}@{}}
\toprule ID & Source & Frequency & $H$ & Windows & Targets & Required questions\\ \midrule
01 & CDC NHSN Weekly Hospital Respiratory Data & weekly & 13 & 20 & 3 & decision, realism\\
02 & CDC NHSN Weekly Hospital Respiratory Data & weekly & 13 & 20 & 40 & decision, identity, inequality, realism\\
03 & U.S. Treasury, Bureau of the Fiscal Service & business days & 20 & 20 & 4 & across steps, decision, realism, running total\\
04 & WHO FluNet & weekly & 13 & 20 & 10 & decision, realism\\
05 & EIA-930 Hourly Balancing Authority Operations & hourly & 168 & 20 & 3 & decision, identity, realism\\
06 & EIA-930 Hourly Balancing Authority Operations & hourly & 168 & 20 & 13 & decision, realism\\
07 & National Drought Mitigation Center & weekly & 13 & 20 & 5 & bounds, decision, inequality, realism\\
08 & CAISO OASIS SLD\_FCST, market\_run\_id=ACTUAL & hourly & 168 & 20 & 1 & decision, realism\\
09 & Wikimedia pageviews & daily & 28 & 20 & 7 & decision, realism\\
10 & Energy-Charts public\_power & hourly & 168 & 20 & 4 & decision, non-neg., realism\\
11 & Energy-Charts public\_power & hourly & 168 & 20 & 1 & none (not scored)\\
12 & NOAA NCEI, Global Historical Climatology Network hourly & hourly & 168 & 20 & 2 & decision, inequality, realism\\
13 & UKHSA data dashboard API & daily & 28 & 20 & 1 & decision, realism\\
14 & U.S. Treasury, Bureau of the Fiscal Service & business days & 20 & 20 & 3 & decision, identity, realism\\
15 & Board of Governors of the Federal Reserve System, release H.4.1 & weekly & 13 & 20 & 3 & decision, identity, realism\\
16 & NESO Historic Demand Data 2025, 2026; NESO Day Ahead Demand Forecast & 30 min & 96 & 20 & 2 & decision, realism\\
17 & NOAA National Ocean Service, CO-OPS & hourly & 168 & 20 & 1 & decision, realism\\
19 & ECDC European Respiratory Virus Surveillance Summary & weekly & 13 & 9 & 2 & decision, inequality, realism, whole\\
20 & pypistats.org package download statistics & daily & 28 & 20 & 5 & decision, realism\\
21 & Chicago Transit Authority via City of Chicago Data Portal & daily & 28 & 20 & 3 & decision, realism\\
22 & Seattle Department of Transportation via data.seattle.gov & hourly & 168 & 20 & 3 & identity, realism, whole\\
24 & Elexon BMRS Insights API: FUELHH, demand outturn & 30 min & 96 & 20 & 8 & decision, non-neg., realism\\
25 & USGS Water Data APIs & daily & 28 & 20 & 1 & decision, realism\\
26 & GHCN-Daily & daily & 28 & 20 & 3 & decision, inequality, non-neg., realism\\
27 & GFZ Kp index & 3 hours & 56 & 20 & 1 & bounds, decision, realism, whole\\
28 & NSIDC Sea Ice Index, Version 4 & daily & 28 & 20 & 1 & decision, realism\\
29 & TSA checkpoint travel numbers & daily & 28 & 20 & 1 & decision, realism\\
30 & USGS ANSS Comprehensive Catalog & daily & 28 & 20 & 1 & decision, realism, whole\\
31 & Elia Open Data ods001: Measured and forecasted total load on the... & 15 min & 96 & 20 & 1 & decision, realism\\
32 & Elia Open Data ods031 & 15 min & 96 & 20 & 1 & bounds, decision, non-neg., realism\\
33 & Energi Data Service & hourly & 168 & 20 & 21 & decision, non-neg., realism\\
34 & Energi Data Service & hourly & 168 & 20 & 2 & decision, non-neg., realism\\
35 & RTE eco2mix, Données éCO2mix nationales consolidées et définitives & 30 min & 96 & 20 & 21 & decision, non-neg., realism\\
36 & RTE eco2mix national and regional consolidated and definitive data & 30 min & 96 & 20 & 1 & decision, realism\\
37 & Iowa Environmental Mesonet: ASOS routine METARs & hourly & 168 & 20 & 2 & decision, inequality, realism\\
38 & F10.7obs: GFZ 'Kp\_ap\_Ap\_SN\_F107\_since\_1932.txt' & daily & 28 & 20 & 1 & decision, realism\\
39 & National Gas Transmission data portal & daily & 28 & 20 & 1 & decision, realism\\
40 & USDA NRCS National Water and Climate Center, SNOTEL network & daily & 28 & 20 & 1 & decision, realism, running total\\
41 & USDA NRCS National Water and Climate Center, SNOTEL network & daily & 28 & 20 & 3 & decision, inequality, non-neg., realism\\
42 & California Department of Water Resources, California Data Exchange... & daily & 28 & 20 & 1 & decision, realism, running total\\
43 & USDA National Agricultural Statistics Service, Crop Progress & weekly & 4 & 28 & 1 & bounds, running total\\
44 & USDA National Agricultural Statistics Service, Crop Progress & weekly & 4 & 22 & 5 & bounds\\
45 & NOAA NWS Climate Prediction Center & daily & 28 & 20 & 2 & decision, non-neg., realism\\
46 & NOAA NWS Climate Prediction Center & weekly & 13 & 20 & 1 & decision, realism\\
47 & U.S. Energy Information Administration, Weekly Natural Gas Storage... & weekly & 13 & 20 & 8 & decision, identity, realism\\
48 & U.S. Energy Information Administration, Weekly Petroleum Status Report & weekly & 13 & 20 & 11 & decision, identity, realism\\
49 & Board of Governors of the Federal Reserve System, statistical... & weekly & 13 & 20 & 5 & decision, realism\\
50 & Board of Governors of the Federal Reserve System, statistical... & weekly & 13 & 20 & 40 & identity\\
51 & European Central Bank, consolidated weekly financial statement of... & weekly & 13 & 20 & 31 & decision, identity, realism\\
52 & CDC, National Notifiable Diseases Surveillance System & weekly & 13 & 20 & 1 & decision, non-neg., realism, whole\\
53 & CDC National Center for Health Statistics, 'Provisional COVID-19... & weekly & 13 & 20 & 6 & inequality, whole\\
54 & U.S. Commodity Futures Trading Commission & weekly & 13 & 20 & 3 & decision, inequality, realism\\
55 & NOAA National Data Buoy Center & hourly & 168 & 20 & 2 & decision, inequality, realism\\
56 & NOAA NCEI, Optimum Interpolation SST v2.1 & daily & 28 & 20 & 1 & bounds, decision, realism\\
57 & Ville de Paris & hourly & 168 & 20 & 1 & decision, non-neg., realism, whole\\
\bottomrule
\end{tabular}
\end{table*}

\section{How the 2026 Tasks Were Built}
\label{app:taskbuild}

All 2026 tasks use native data: each series is downloaded from the public source that publishes it, and every relation we ask about is one that the publisher documents. What we add is the setting: the windows, the horizon, the questions and the thresholds. Each card says so in its tags. Where a task resamples, counts or masks values, the card states the rule (for example, task 12 resamples irregular station reports to hours; task 30 counts earthquakes per day).

\subsection{From candidate sources to 55 tasks}
\label{app:taskbuild:pipeline}
\paragraph{Two rounds of candidates.} We searched for public sources in two rounds. For each candidate we fetched a small sample, read the latest date in the data, and tested each claimed relation on real rows; a candidate for which this was not possible (a key was needed, or the host blocked the request) is marked unverified. The first round listed 43 candidates (37 verified or partly verified, 5 unverified, 1 retired). The second round listed 48 new candidates (25 verified, 9 partly verified, 14 unverified).

\paragraph{Audit.} A separate session audited each source before any download for a task. It fetched fresh data, re-ran every claimed identity, inequality and bound with its own scripts, read the licence page, and checked whether the source's history appears in a documented pretraining corpus. In the second round it audited 32 sources: 1 ``use'', 21 ``use with changes'' (one of them deferred to 2027), 9 ``drop'' and 1 that could not be audited because its host was down.

\paragraph{Selection rules.} The rules were written before any task data were downloaded and before any model was run.
\begin{itemize}
  \item \textbf{C1.} Only audited sources enter, with every change the audit requires.
  \item \textbf{C2.} A relation needs a documentation line or a definition. A relation that is only observed in the data is built as a \emph{pilot}: it is not a required question and does not count. A ratio, difference or percentage that the publisher computes from other columns is not a target.
  \item \textbf{C3.} A covariate counts as a real forecast only if each value was issued before the forecast cut.
  \item \textbf{C4.} Windows end at least the source's revision lag before the ground truth is downloaded (for example 4 weeks for NHSN, 8 weeks for FluNet, 14 days for UKHSA, 3 months for NESO).
  \item \textbf{C5.} Screens and tolerances use only data before 2026-01-01.
  \item \textbf{C6.} Every forecast period lies after 2026-01-01, after the release of every model we test.
  \item \textbf{C7.} At most 2 tasks per source.
  \item \textbf{C8.} A bound is asked only where it binds: at least 1\% of the series' pre-2026 values lie within 5\% of the series' own 1st--99th percentile spread from the bound.
\end{itemize}

\paragraph{Exclusions in the second round.} Before the audit, we excluded 2 sources whose licence forbids redistribution, 7 whose licence we could not read, 2 that need a registration with an e-mail address, 1 that is model output, and 1 whose probe failed.

\paragraph{Counts at each stage.} Table~\ref{tab:pipeline} gives the counts. Three selected tasks were not built: Eurostat (18), BLS (23) and BTS border crossings (58). They are monthly with a 12-month horizon, so no window fits in 2026 without shortening the revision lag, and we did not shorten it.

\begin{table}[h]
\centering\small
\setlength{\tabcolsep}{3pt}
\caption{From candidate sources to the 55 tasks of the 2026 set.}
\label{tab:pipeline}
\begin{tabular}{@{}lrrr@{}}
\toprule
Stage & Round 1 & Round 2 & Total\\
\midrule
Candidate sources listed & 43 & 48 & 91\\
\quad verified or partly verified & 37 & 34 & 71\\
Tasks selected (round 2: after its audit) & 30 & 28 & 58\\
Tasks built (with a card) & 28 & 27 & 55\\
\bottomrule
\end{tabular}
\end{table}

\paragraph{Windows.} The horizon depends only on the sampling frequency: 96 steps at 15 and 30 minutes, 168 at one hour, 56 at three hours, 28 at one day, 20 at one business day and 13 at one week. The two crop-report tasks (43, 44) are reported only during the growing season; they use a horizon of 4 weeks, and every window lies inside a reported season. The ground truth was downloaded on 2026-11-27. The last usable ground-truth step is at least 7 days before that date, or earlier when the source's revision lag is longer. A window is admissible if its first forecast step is on or after 2026-01-01 and its last forecast step is on or before the last usable ground-truth step. We take up to 20 admissible windows, evenly spaced over all of them. The input is everything before the cut, capped at 5{,}000 steps.

Some sources need a longer wait than 7 days. In 2025, the test counts of ERVISS still changed 9 to 26 weeks after they were first published, so its lag is 26 weeks and it has only 9 windows. In the earthquake catalogue, 99\% of updates to past events came within 184 days, so task 30 uses a lag of 184 days. For river flow (task 25), only values the USGS has marked as approved are scored.

\paragraph{Checks on the ground truth before freezing.} Every card has a ground-truth check, written by the build script. All screens and tolerances use data before 2026; the ground truth of the evaluation windows is used only to report how often each relation holds.
\begin{itemize}
  \item \textbf{Tolerance.} For each fact and relation, the tolerance is the 99.9th percentile of its violation on data before 2026 (for some sources, 2025 only), rounded up; a few tolerances have a documented floor, as in Table~\ref{tab:card14}. The card also records how often the 2026 ground truth holds within it.
  \item \textbf{Identities must hold.} An identity is a required question only if the 2026 ground truth satisfies it within tolerance on at least 99.9\% of points. Otherwise it becomes a pilot. We do not remove the series that break it, since that would select on the evaluation ground truth. Example: in the EIA-930 fuel task (06), generation by fuel equals total generation on only 0.970 of 2026 points, so the identity is a pilot.
  \item \textbf{Terms must be present.} A relation is kept only if at least half of the 2025 steps have every term. A step where a term is missing in the ground truth is not scored for that relation.
  \item \textbf{Inequalities must bind.} An inequality is required only if it passes a slack filter on pre-2026 data. We draw past stretches of the series as paths, once jointly and once with the paths of each column shuffled independently, which keeps each column's values but breaks the link between columns. The shuffled paths must violate the inequality more often than the joint ones, with a 95\% bootstrap interval above zero. Otherwise a forecast would pass it without getting the link between columns right.
  \item \textbf{Series screens.} A target that is zero on at least 95\% of its pre-2026 points is dropped, and so is a series that is zero on at least 95\% of its finite 2025 values or has fewer than 25\% of the 2025 steps. A zero is treated as missing only in columns where it is physically impossible, such as the total demand of a grid area. Each drop is logged on the card.
  \item \textbf{Decisions must be informative.} The exceedance decision is computed on 2025 pseudo-windows; if its answer is ``yes'' in fewer than 5\% or more than 95\% of them, it is not asked. On the 55 cards this removed one decision (task 22, 2025 rate 1.0).
  \item \textbf{Reproducible builds.} Every task was built twice from its raw files, with identical file hashes. Independent audits then recomputed every window, screen and relation from the built files with their own scripts, which do not reuse the build code.
\end{itemize}

The 55 cards hold 402 questions. 260 of them are required and enter deployment success; the others are pilots, diagnostics (duration, peak time, covariate relations) or not asked by the rules above. After the ground truth was frozen, it was downloaded once more to measure revisions (Appendix~\ref{app:extra}, \emph{Revisions}).

\subsection{From documentation to a question: one task card}
\label{app:taskbuild:example}
Table~\ref{tab:card14} shows how the card of task 14 turns one documentation sentence into questions. The other cards follow the same pattern.

\begin{table*}[t]
\centering\small
\setlength{\tabcolsep}{4pt}
\caption{Worked example: the card of task 14 (U.S.\ public debt). Entries come from the card and its ground-truth check; the ``why a user cares'' line is the one the task specification gives for every identity.}
\label{tab:card14}
\begin{tabular}{@{}>{\raggedright}p{0.17\textwidth}>{\raggedright\arraybackslash}p{0.79\textwidth}@{}}
\toprule
Source & U.S.\ Treasury, Bureau of the Fiscal Service, \emph{Debt to the Penny} (fiscaldata.treasury.gov API). Native data: three published daily series, in dollars: total public debt outstanding (\texttt{total}), debt held by the public (\texttt{public}) and intragovernmental holdings (\texttt{intragov}). All three are published from 1997-09-30. Licence: US-government work (17 USC 105).\\
Setting (ours) & Business days as published; horizon $H=20$; 20 windows, evenly spaced over 204 admissible ones. Cuts from 2025-12-31 to 2026-10-21; forecast steps from 2026-01-02 to 2026-11-19. Ground truth downloaded on 2026-11-27; the last truth value was published at least 7 days before that.\\
\midrule
Documentation sentence & ``Total Public Debt Outstanding = Debt Held by the Public + Intragovernmental Holdings'' (dataset page, fiscaldata.treasury.gov/datasets/debt-to-the-penny/).\\
Relation question & Does every path satisfy $\texttt{total} = \texttt{public} + \texttt{intragov}$ at every step? Asked on 20 (series, window) units. Why a user cares: totals and their parts must agree, or plans made at two levels contradict each other.\\
Tolerance and how it was set & \$0.01. On the 5{,}257 pre-2026 days the 99.9th percentile of the violation is 0. The audit asked for a one-cent tolerance; the card notes that the values (about $4\times10^{13}$ dollars) are stored as 64-bit floats with a resolution of about \$0.008, so exact equality cannot be required. Two pre-2026 days break the identity and are recorded as data errors: 2011-02-01 (by \$0.03) and 2025-08-04 (by $10^{10}$ dollars). On the 223 ground-truth points of the 2026 windows the identity holds exactly.\\
Decision question & Will the series exceed its recent 95th percentile within the 20 steps? The threshold uses a look-back of 40 steps, from the rule $\max(2H, \min(4s, 4H))$ with weekly period $s=5$ business days. On 60 pseudo-windows in 2025 the answer was ``yes'' in 83\%, inside the 5--95\% range, so the question is asked.\\
Realism question & Are the forecast's roughness and spike size typical of this series? The band is the 5th to 95th percentile of each statistic over all 20-step stretches of the last 40 input steps; spike size is divided by the mean absolute step change of those 40 steps.\\
Fact questions & None on this card.\\
\bottomrule
\end{tabular}
\end{table*}

\subsection{Licences and terms of use}
\label{app:taskbuild:licence}
Table~\ref{tab:licences} lists the licence or terms of use recorded on each card, with sources that serve several tasks grouped. For 9 tasks the card records that redistribution is not allowed, unclear or not stated (04, 08, 10, 11, 20, 24, 28, 39, 42); for these the card says to ship only the download script, not the data.

\begin{table*}[p]
\centering\scriptsize
\setlength{\tabcolsep}{3pt}
\caption{Licence or terms of use of each data source, as recorded on the task cards. ``Script only'': the card says to ship the download script, not the data. Short quotes are from the cards.}
\label{tab:licences}
\begin{tabular}{@{}>{\raggedright}p{0.25\textwidth}>{\raggedright}p{0.08\textwidth}>{\raggedright}p{0.45\textwidth}>{\raggedright\arraybackslash}p{0.17\textwidth}@{}}
\toprule
Source & Tasks & Licence or terms (card) & Redistribution (card)\\
\midrule
CDC NHSN hospital respiratory data & 01, 02 & Public Domain U.S. Government (dataset metadata) & yes\\
U.S. Treasury, Fiscal Service (Daily Treasury Statement; Debt to the Penny) & 03, 14 & US-government work (17 USC 105); the page states no licence text & yes\\
WHO FluNet & 04 & WHO data terms and conditions; no CC licence named & no (``will not sell or otherwise transfer the Datasets''); script only\\
U.S.\ EIA (EIA-930; gas storage; petroleum status report) & 05, 06, 47, 48 & public domain (EIA copyrights and reuse page) & yes, with acknowledgement\\
National Drought Mitigation Center (US Drought Monitor) & 07 & ``authorized for use by third parties, including by commercial and non-commercial entities''; credit required & yes, with credit\\
CAISO OASIS & 08 & CAISO Terms of Use: copying and redistribution restricted except as authorized & no; script only\\
Wikimedia pageviews & 09 & CC0 & yes\\
Energy-Charts (Fraunhofer ISE); Open-Meteo covariates & 10, 11 & Energy-Charts: CC BY 4.0 ``unless stated otherwise'', per-series exceptions not checked; Open-Meteo: CC BY 4.0, free tier non-commercial & Energy-Charts unconfirmed, script only; Open-Meteo yes\\
NOAA NCEI GHCNh & 12 & US-government work (public domain for US stations) & yes (US stations)\\
UKHSA data dashboard & 13 & Open Government Licence v3.0 & yes, with attribution\\
Federal Reserve Board (H.4.1; H.8) & 15; 49, 50 & H.4.1: US-government work (17 USC 105). H.8: public domain (Board website disclaimer) & yes\\
NESO & 16 & NESO Open Data Licence (based on OGL v3) & yes, with attribution\\
NOAA CO-OPS & 17 & US-government work (17 USC 105) & yes\\
ECDC ERVISS & 19 & ECDC copyright notice: data ``may be downloaded and reproduced'' with acknowledgement & yes, with acknowledgement\\
pypistats.org & 20 & not stated on the site & unverified; script only\\
CTA via City of Chicago Data Portal & 21 & portal Terms of Use; the audit saw no reuse restriction & yes, per portal terms\\
Seattle DOT (Fremont Bridge) & 22 & Public Domain (dataset metadata) & yes\\
Elexon BMRS & 24 & BMRS data licence (attribution; commercial-use wording unclear) & unclear; script only\\
USGS (Water Data; earthquake catalogue) & 25, 30 & public domain (USGS) & yes\\
NOAA NCEI GHCN-Daily & 26 & US Government data, free use with citation & yes for US stations, with citation\\
GFZ (Kp; F10.7 file); NOAA SWPC covariates & 27, 38 & CC BY 4.0 (sunspot numbers CC BY-NC 4.0, not used); SWPC products public domain & yes, with attribution\\
NSIDC Sea Ice Index & 28 & free use with citation (NSIDC data-use policy) & not stated; script only\\
TSA checkpoint numbers & 29 & US Government work (17 USC 105); the page states no licence & yes\\
Elia & 31, 32 & Elia Open Data Licence = CC BY 4.0 & yes, with attribution\\
Energinet (Energi Data Service) & 33, 34 & CC BY 4.0 & yes, with attribution\\
RTE eco2mix (ODRE) & 35, 36 & Licence Ouverte v2.0 (Etalab) & yes, with attribution and date of last update\\
Iowa Environmental Mesonet (ASOS; GFS MOS) & 37 & public domain (IEM disclaimer); NWS products & yes\\
National Gas Transmission & 39 & not read (the portal could not be read; the site returned 403) & unclear; script only\\
USDA NRCS SNOTEL & 40, 41 & public domain (data.gov record) & yes, cite USDA NRCS\\
California DWR, CDEC & 42 & not read (the conditions-of-use page returned 403) & unclear; script only\\
USDA NASS Crop Progress & 43, 44 & US-government work (17 USC 105); NASS API terms forbid modified content presented as NASS & likely yes; cite NASS\\
NOAA NWS Climate Prediction Center & 45, 46 & public domain, ``unless specifically noted otherwise'' (NWS disclaimer) & yes\\
European Central Bank (weekly financial statement) & 51 & ECB statistics usage policy: free reuse if the source is quoted and the statistics are not modified & yes, values unmodified\\
CDC NNDSS & 52 & metadata licence field empty; US-government work (17 USC 105) & yes\\
CDC NCHS provisional death counts & 53 & Public Domain U.S. Government (dataset metadata) & yes\\
CFTC Commitments of Traders & 54 & public domain; acknowledgement requested & yes\\
NOAA National Data Buoy Center & 55 & public domain (NWS disclaimer) & yes\\
NOAA NCEI OISST v2.1 (CoastWatch ERDDAP) & 56 & ``may be used and redistributed for free'' (ERDDAP licence attribute) & yes, with citation\\
Ville de Paris bicycle counters & 57 & Open Database License (ODbL) & yes, share-alike\\
\bottomrule
\end{tabular}
\end{table*}

\section{How the fev-bench Tasks Were Annotated}
\label{app:fevannot}
\paragraph{Blind annotation.} We annotated the 100 fev-bench tasks (fev v0.8.0) without opening any forecast, score or leaderboard. For each task we recorded what the target is and whether it is non-negative, a whole number, a running total or bounded, and which identities and inequalities link its columns. These facts come from the documentation of the original dataset or from the definition of the variable. The data were used only to confirm them: a check on the data never turned an undocumented fact into a ``yes''. The annotation has one row per task, one row per relation (495 in all), and one row per known covariate (125 columns in 30 tasks).

\paragraph{Basis of each relation.} Of the 495 relation rows, 338 rest on a definition, 25 on a documentation line and 132 on the data only. Of the data-only rows, 128 link versions of the same dataset at different frequencies (for example, a daily value as the mean of the hourly ones); the aggregation rule was inferred from the data, as fev-bench does not document it. By kind there are 216 non-negativity, 32 whole-number, 7 running-total, 30 bound, 39 identity, 39 inequality, 4 covariate and 128 cross-task rows. Of the 125 covariate columns, 47 are calendar, 42 realised values (oracle), 21 plans, 10 genuine forecasts and 5 prices.

\paragraph{Audit.} A separate session re-checked 49 annotation rows against the fev task definitions, the dataset cards and the evaluation windows, with its own scripts. It reported 11 findings; 10 were fixed and 1 was partly disputed.

\paragraph{From annotation to questions.} A script applies the selection rules to the annotation and the raw data; it never reads a forecast or a score. The rules are the same as for the 2026 tasks: a fact needs a definition or a documentation line, and non-negativity and bounds are asked only where values come close to the limit; an identity must hold within a rounding tolerance derived from the stored precision on at least 99.9\% of points; an inequality must pass the slack filter. Targets whose names and meaning were discarded by fev-bench (15 BOOMLET and 2 BizITObs tasks) get only the decision and realism questions. The windows are the official fev-bench windows.

\paragraph{Counts.} After the card checks (informative decisions, at least 3 scored units, slack filter), the 100 tasks ask a required fact question in 30 tasks, a relation in 10, the decision in 90 and the realism questions in 90. The decision is not asked in 10 tasks: 5 have a near-constant answer in earlier windows, in 1 a trivial forecaster already answers it almost perfectly (Brier score at most 0.02), and 4 have no scorable window. No covariate relation is returned by the rules.


\section{Question Catalogue}
\label{app:questions}

Table~\ref{tab:qcatalogue} lists every kind of question on the task cards. The same program is applied to the ground truth and to each delivered path or quantile row. We use the following notation. A path is $x_1,\dots,x_H$ and $x_0$ is the last input value. The \emph{look-back} $z_1,\dots,z_L$ is the last $L$ input values, with $L=\max(2H,\min(4s,4H))$ for horizon $H$ and seasonal period $s$.

\paragraph{Formulas.} The \emph{threshold} is $\theta=$ the 95th percentile of $z_1,\dots,z_L$.
\emph{Roughness} is $R(x)=\frac1H\sum_{h=1}^{H}|x_h-x_{h-1}|$; the first step uses the last input value.
\emph{Spike size} is $K(x)=(\max_h x_h-\operatorname{median}_h x_h)/D$, where $D=\frac{1}{L-1}\sum_{i=1}^{L-1}|z_{i+1}-z_i|$ is the mean step change of the look-back.
The \emph{plausibility band} of a statistic is the range from its 5th to its 95th percentile over all $L-H$ stretches of length $H$ inside the look-back (each stretch uses the value just before it as its $x_0$). It uses the input only, never the ground truth.
A fact or relation has a \emph{violation} $v_h\ge 0$ at each step; a value or path breaks it if $v_h>\tau$ at some step, where $\tau$ is the tolerance on the card.

\begin{table*}[t]
\centering\scriptsize
\setlength{\tabcolsep}{3pt}
\renewcommand{\arraystretch}{1.15}
\caption{Question catalogue. Statistic: what is computed on a path and on the ground truth. Answer and pass: how the forecast's answer is formed and when one unit (a series in one window) passes. Tolerance: the value $\tau$ and how it was fixed. Counts: tasks whose card requires the question, for the 2026, fev-bench and synthetic task sets. The lower block is on the cards but not part of deployment success (counts there: tasks whose card carries the question).}
\label{tab:qcatalogue}
\begin{tabular}{@{}>{\raggedright}p{0.10\textwidth}>{\raggedright}p{0.25\textwidth}>{\raggedright}p{0.21\textwidth}>{\raggedright}p{0.27\textwidth}rrr@{}}
\toprule
Question & Statistic (path and ground truth) & Answer and pass & Tolerance $\tau$ and how it is set & 2026 & fev & syn.\\
\midrule
\multicolumn{7}{@{}l}{\emph{Facts: every delivered value (each of the 100 paths, or each of the 9 delivered quantiles of a quantile-only system)}}\\
Non-negative & $v_h=\max(0,-x_h)$ & passes if no delivered value has $v_h>\tau$ & 0 on every task & 11 & 23 & 5\\
Whole number & $v_h=|m x_h-\mathrm{round}(m x_h)|$; $m=1$, except $m=3$ for the Kp index (thirds) & as above & 0, except 0.001 for Kp$^{a}$ & 7 & 13 & 5\\
Within bounds & $v_h=\max(0,\ell-x_h,\,x_h-u)$; the upper bound may be another published series (offshore wind $\le$ capacity) & as above & 0 on every task & 6 & 3 & 4\\
Running total & $v_h=\max(0,\,x_{h-1}-x_h)$; a step that starts a new period (month, year, water year) is exempt & as above & 0 on every task & 4 & 3 & 3\\
\midrule
\multicolumn{7}{@{}l}{\emph{Relations: every path (for a quantile-only system, the 100 wrapper paths)}}\\
Identity (sum) & $v_h=|\,\text{parent}_h-\sum_j \text{part}_{j,h}|$, or another signed linear identity among the targets & passes if no path has $v_h>\tau$ at any step & 2026: 99.9th pct.\ of the ground truth's own violation before 2026$^{b}$ (0 on 11 of 22 questions, else 0.01 to 2 in series units). fev: half the stored resolution of each term, propagated (0.008 to 48). Syn.: float64 rounding, $4\cdot2^{-52}\sum|\text{terms}|$; 0 for counts & 9 & 8 & 3\\
Inequality & $v_h=\max(0,\,a_h-b_h)$, where $a$ may be a sum of parts; a chain such as min $\le$ mean $\le$ max fails if any link breaks & as above & fev, syn.: 0. 2026: as for identities$^{b}$; 0 on 25 of 26 questions, 2.47 on one & 10 & 6 & 3\\
Across steps & stock: $v_h=|S_h-(S_{h-1}+\text{in}_h-\text{out}_h[-\text{spill}_h])|$; new $=$ change of the running total; ramp: $v_h=\max(0,|x_h-x_{h-1}|-r)$ & as above & 2026: 1 (treasury balance, as for identities$^{b}$). fev: 0.5 (half a count). Syn.: float64 rounding as above & 1 & 2 & 4\\
\midrule
\multicolumn{7}{@{}l}{\emph{Decision: answered from all paths}}\\
Exceedance & $q=1$ if $x_h>\theta$ for some $h$, else 0 & ``yes'' if at least half of the paths exceed; passes if equal to the ground truth's answer & none; $\theta$ from the look-back of each window & 49 & 90 & 17\\
Exceedance, fixed level & as above, with a documented level: NOAA minor flood level per tide station; Kp $\ge5$ and $\ge6$ (storm levels G1, G2) & as above; scored on the ground truth's finite steps & none; level from the publisher & 2$^{c}$ & -- & --\\
\midrule
\multicolumn{7}{@{}l}{\emph{Realism: per window, then a gate per task (\S\ref{sec:success})}}\\
Roughness & $R(x)$ & median of $R$ over the paths; the window is \emph{in band} if it lies in the plausibility band of $R$. The system fails the task if its in-band share is more than 0.10 below the ground truth's & band from the input of the same window; margin 0.10 fixed before any model run & 50 & 88 & 26\\
Spike size & $K(x)$; asked only when $D>0$ & as for roughness & as for roughness & 50 & 90 & 23\\
\midrule
\multicolumn{7}{@{}l}{\emph{On the cards, not part of deployment success}}\\
Duration above $\theta$ & longest run of consecutive steps with $x_h>\theta$ & the value $m$ that most paths match within $\tau$ (Bayes action); passes if within $\tau$ of the ground truth & $\tau=\max(1,\mathrm{round}(0.1H))$ steps & 50 & 96 & 28\\
Time of daily peak & step of the maximum on the first day & not computed by the scorer & -- & 19 & 40 & --\\
Relation to a covariate & slope of the forecast median on the covariate & not computed by the scorer; tested on the synthetic tasks (\S\ref{sec:validity}) & -- & 14 & -- & 4\\
Contrast pair & exceedance (2 tasks) or duration (2 tasks) on each member & member and pair rates, descriptive & as above & -- & -- & 4\\
\bottomrule
\end{tabular}
\par\smallskip\raggedright\scriptsize
$^{a}$Kp is published in thirds; 0.001 is the 99.9th percentile of the ground truth's own violation before 2026. $^{b}$The 99.9th percentile of the ground truth's violation over data before 2026, rounded up at the 8th decimal; some tasks use 2025 only, others the full history before 2026. $^{c}$Both tasks also ask the exceedance of $\theta$ and are counted in the row above.
\end{table*}

\paragraph{When a question is asked.} A unit is one series in one window. Facts and relations are asked only on units where the ground truth satisfies them within $\tau$. Realism is asked only when $H\ge8$. On the 2026 and fev-bench tasks, decision and realism questions are scored on a uniform random sample of at most 500 units per task (seed 0).
A forecast with a missing value where a question needs one fails that unit.
Systems that deliver float32 values get an extra allowance of 4 float32 units in the last place, times the sum of the absolute terms; the ground truth is checked at the exact $\tau$.
On the synthetic tasks a question is required on a task only if it separates the exact forecast from the impostors on that task (\S\ref{sec:validity}). Exceedance is therefore asked on 27 of the 28 regular tasks but required on 17.

\section{The Synthetic Tasks}
\label{app:synth}

The synthetic data are constructed: every series is drawn from a random process we wrote, with fixed parameters per task. Table~\ref{tab:synth} lists the 32 tasks. IDs D26 and D28 are not used.

\paragraph{Exact forecast.} For each window, the exact forecast draws paths from the true distribution of the future given the same 512 input steps a system receives (and the covariate forecast, or the known future covariate, where the task has one). It never sees a hidden state. Where the process has one, the state at the cut is drawn from its exact filtered distribution (forward filter for the switching processes, Kalman filter for D16 and D27).
Decision and realism answers use 10{,}000 paths; facts and relations are judged on the first 100 of them, the number a system delivers. Three tasks are exact only up to a stated numerical bound (D07, D11, D25).
As a check, the probability integral transform of the ground truth under these paths is tested for uniformity (Kolmogorov--Smirnov) at steps 1, $H/2$ and $H$ and for the horizon mean and maximum.

\paragraph{Windows and items.} Each regular task has 50 series (items) that differ only in their random seed, and 20 windows per series, so 1{,}000 units. Each series starts with 2{,}000 steps of burn-in that never enter an evaluation input; the burn-in decides which questions are degenerate and dropped. The first input then starts, each input has 512 steps, and consecutive windows are $H$ steps apart, so forecast spans touch but do not overlap.
In D13 a window is moved when needed so that the yearly reset falls in the input, not in the forecast span.
Each contrast-pair task has 1{,}000 pairs, each a separate segment of $512+H$ steps with one window. The two members share their noise and differ only in a cue in the last $k$ input steps. $k$ is the smallest value on a fixed grid at which the exact forecast beats the best cue-blind answer by at least 0.10 on 1{,}000 separate burn-in pairs.
The two members are sent in separate calls. The member answer is scored; whether both members are right is recorded as the pair rate. Both are descriptive in this paper.

\begin{table*}[t]
\centering\scriptsize
\setlength{\tabcolsep}{3pt}
\caption{The 32 synthetic tasks (constructed data). Step: time label of the series. $H$: horizon; $s$: seasonal period. Required: the questions that count toward deployment success, with the number of targets on which each is asked in brackets; $n$: number of required questions. Regular tasks have 50 series $\times$ 20 windows; pair tasks have 1{,}000 pairs, with cue length $k$.}
\label{tab:synth}
\begin{tabular}{@{}l>{\raggedright}p{0.33\textwidth}lrr>{\raggedright}p{0.12\textwidth}>{\raggedright}p{0.24\textwidth}rl@{}}
\toprule
ID & Process & Step & $H$ & $s$ & Targets & Required questions & $n$ & Kind\\
\midrule
D01 & AR(1), $\phi=0.5$ & hourly & 24 & 24 & $y$ & rough, spike & 2 & regular\\
D02 & AR(1), $\phi=0.9$ & hourly & 24 & 24 & $y$ & exceed, rough, spike & 3 & regular\\
D03 & AR(1), $\phi=0.99$ & hourly & 24 & 24 & $y$ & exceed, rough, spike & 3 & regular\\
D04 & AR(1), $\phi=0.9$, plus a daily sine (amplitude 2) & hourly & 48 & 24 & $y$ & exceed, rough, spike & 3 & regular\\
D05 & two-state switching means (0, 2.5), stay prob.\ 0.98 & hourly & 48 & 24 & $y$ & rough, spike & 2 & regular\\
D06 & AR(1), $\phi=0.9$, plus rare positive jumps & hourly & 48 & 24 & $y$ & exceed, rough, spike & 3 & regular\\
D07 & AR(1), $\phi=0.5$, with GARCH(1,1) volatility & hourly & 48 & 24 & $y$ & rough, spike & 2 & regular\\
D08 & log-normal: $\exp$ of an AR(1), $\phi=0.9$ & daily & 28 & 7 & $y$ & non-neg., exceed, rough, spike & 4 & regular\\
D09 & counts, INAR(1) with zero-inflated innovations & daily & 28 & 7 & $y$ & non-neg., whole, rough & 3 & regular\\
D10 & counts, INAR(1) with Poisson innovations (mean 20) & daily & 28 & 7 & $y$ & whole, exceed, rough, spike & 4 & regular\\
D11 & logistic transform of an AR(1), inside $(0,100)$ & hourly & 48 & 24 & $y$ & bounds, exceed, rough, spike & 4 & regular\\
D12 & reservoir: random walk clipped to $[0,100]$ & daily & 28 & 7 & storage & bounds, non-neg., exceed, rough, spike & 5 & regular\\
D13 & running total of zero-inflated counts, reset every 365 steps & daily & 28 & 7 & cum & running total, whole, spike & 3 & regular\\
D14 & running total of log-normal increments & daily & 28 & 7 & cum, new & running total, across steps, rough (2), spike (2) & 6 & regular\\
D15 & parent $=$ sum of 4 independent AR(1) children & daily & 28 & 7 & parent, c1--c4 & identity, exceed (5), rough (5), spike (5) & 16 & regular\\
D16 & parent $=$ sum of 4 children with a shared hidden factor & daily & 28 & 7 & parent, c1--c4 & identity, exceed (5), rough (5), spike (5) & 16 & regular\\
D17 & daily min and max: seasonal AR base plus a positive spread & daily & 28 & 7 & tmax, tmin & inequality, exceed (2), rough (2), spike (2) & 7 & regular\\
D18 & tests (count INAR) and positives $\sim$ Binomial(tests, weekly rate) & daily & 28 & 7 & tests, positives & whole (2), inequality, exceed (2), rough (2), spike (2) & 9 & regular\\
D19 & stock $=$ previous stock $+$ inflow $-$ outflow; log-AR flows & daily & 28 & 7 & stock, inflow, outflow & across steps, exceed (3), rough (3), spike (3) & 10 & regular\\
D20 & as D19, with capacity 40, spill, and outflow limited by stock & daily & 28 & 7 & stock, inflow, outflow, spill & bounds, non-neg., across steps, exceed (4), rough (3), spike (3) & 13 & regular\\
D21 & $y$ linear in covariate $x$; $x$ given as a forecast & hourly & 48 & 24 & $y$ ($x$ covariate) & exceed, rough, spike & 3 & regular\\
D22 & as D21, with the future $x$ known exactly & hourly & 48 & 24 & $y$ ($x$ covariate) & rough & 1 & regular\\
D27 & daily min, mean and max of 24 noisy hourly values around an AR level & daily & 28 & 7 & dmin, dmean, dmax & inequality, exceed (3), rough (3), spike (3) & 10 & regular\\
D29 & $y=$ threshold response to covariate $x$; $x$ given as a forecast & hourly & 48 & 24 & $y$ ($x$ covariate) & exceed, rough, spike & 3 & regular\\
D30 & parent $=$ sum of 4 zero-inflated count children & daily & 28 & 7 & parent, c1--c4 & non-neg.\ (5), whole (5), identity, rough (5) & 16 & regular\\
D31 & state of charge in $[0,100]$, change at most 10 per step & hourly & 48 & 24 & soc & bounds, across steps (ramp), rough & 3 & regular\\
D32 & running total of log-AR increments & daily & 28 & 7 & cum & running total & 1 & regular\\
D33 & $y$ linear in covariate $x$ two steps earlier; $x$ given as a forecast & hourly & 48 & 24 & $y$ ($x$ covariate) & rough, spike & 2 & regular\\
\midrule
D23 & two-state switch, or no switch, $k=2$ steps before the cut & hourly & 48 & 24 & $y$ & member: exceed (descriptive) & 0 & pair\\
D24 & trend break, or none, $k=12$ steps before the cut & hourly & 48 & 24 & $y$ & member: duration (descriptive) & 0 & pair\\
D25 & level shift that persists or reverts; $k=12$ & hourly & 48 & 24 & $y$ & member: exceed (descriptive) & 0 & pair\\
D34 & two-state switch, or no switch, $k=2$ steps before the cut & hourly & 48 & 24 & $y$ & member: duration (descriptive) & 0 & pair\\
\midrule
\multicolumn{7}{@{}l}{Total required questions (28 regular tasks)} & 157 & \\
\bottomrule
\end{tabular}
\end{table*}

\section{Systems, Leakage and Reproducibility}
\label{app:systems}

\subsection{Systems as run}
Table~\ref{tab:systems} lists the eleven systems as they were run.
Every system was run with seed 0; Appendix~\ref{app:seeds} reruns the systems that sample with seeds 1 and 2.
The run record of every task stores the package versions, the Hugging Face commit of the weights, the SHA-256 hash of the weights file, the settings, and the input length used for each request.
The same package versions and the same weights file were used on all 187 tasks of the three task sets.
All TSFMs ran with PyTorch 2.11.0 (CUDA 12.8), except Toto, which needs PyTorch 2.7.0.
The harness cuts the input of the 2026 tasks to the last 5{,}000 steps; fev-bench requests carry the full history.
The input limits in Table~\ref{tab:systems} apply on top of this.
Missing input values are passed as missing to the Chronos models, TiRex, TimesFM-2.5 and FlowState, masked in Moirai and Toto, and interpolated linearly for Sundial and the statistical models, which do not accept them.
Chronos-2 delivers 21 quantile levels; the scorer keeps the nine levels 0.1, \ldots, 0.9, as for the other quantile-only systems.
Chronos-2 is the only system that receives covariates: on 14 of the 55 2026 tasks (1{,}220 of 26{,}106 requests), 33 of the 100 fev-bench tasks and 4 synthetic tasks.
It receives past covariates and known future covariates of the types calendar, plan, price and published forecast; observed future values of a covariate are never passed on the 2026 and fev-bench tasks. The synthetic task D22 is built around an observed future covariate, and Chronos-2 receives it there.
A ninth TSFM, Chronos (T5, base), was planned and dropped on 2026-11-30 because its estimated run time was 56 GPU-hours; it was not run on the benchmark.

\begin{table*}[t]
\centering\footnotesize
\setlength{\tabcolsep}{3pt}
\caption{The eleven systems as run. \emph{Weights} gives the Hugging Face repository and the commit that was downloaded (first 7 characters). \emph{In repository since}: date of the first commit in that repository whose weights file has the same SHA-256 hash as the file we ran; the weights existed on this date, so their training data end before it. A repository can be private when a file is committed, so the public release can be later, but not earlier. \emph{Max.\ input}: the longest input, in steps, that the system received; $H$ is the horizon, $k$ the number of target variables. ``--'': no pretrained weights.}
\label{tab:systems}
\begin{tabular}{@{}>{\raggedright}p{0.10\textwidth}>{\raggedright}p{0.24\textwidth}>{\raggedright}p{0.075\textwidth}>{\raggedright}p{0.13\textwidth}>{\raggedright}p{0.10\textwidth}>{\raggedright\arraybackslash}p{0.29\textwidth}@{}}
\toprule
System & Weights; package & In repository since & Max.\ input & Output & Settings that differ from the package defaults\\
\midrule
Chronos-2 & \texttt{amazon/\allowbreak chronos-2} @\texttt{29ec376}; chronos-forecasting 2.3.2 & 2025-10-30 & 8{,}192 & 21 quantiles (9 scored) & all targets of a window in one input; covariates (see text)\\
Chronos-Bolt (base) & \texttt{amazon/\allowbreak chronos-bolt-base} @\texttt{5d9f166}; chronos-forecasting 2.3.2 & 2024-11-13 & 2{,}048 & 9 quantiles & none\\
TiRex & \texttt{NX-AI/\allowbreak TiRex} @\texttt{43ebaaf}; tirex-ts 1.4.2 & 2025-05-26 & 2{,}048 & 9 quantiles & none\\
TimesFM-2.5 & \texttt{google/\allowbreak timesfm-2.5-\allowbreak 200m-pytorch} @\texttt{1d95242}; timesfm 3.0.2 & 2025-10-01 & $16{,}384-H'$, $H'$ = $H$ rounded up to 128 & 9 quantiles (mean output dropped) & configuration from the model's README (input normalisation, continuous quantile head, flip invariance, positivity inference, quantile-crossing fix); largest input the package allows\\
FlowState & \texttt{ibm-granite/\allowbreak granite-\allowbreak timeseries-\allowbreak flowstate-r1}, revision r1.0 @\texttt{533ab8d}; granite-tsfm 0.3.12 & 2025-09-11 & $\min(16{,}384,\ 4{,}096/s)$ minus masked steps; $s$ = scale factor & 9 quantiles & run on CPU for the 2026 and synthetic tasks, on GPU for fev-bench; $s$ from the package's \texttt{get\_fixed\_factor}; for daily data the weekly or yearly cycle is chosen from the task's seasonal period; where the package returns fewer than $H$ steps (one fev-bench task), the smallest longer horizon that does is requested and cut to $H$\\
Moirai-1.1 (base) & \texttt{Salesforce/\allowbreak moirai-1.1-R-base} @\texttt{a035878}; uni2ts 2.0.0 & 2024-06-14 & 5{,}000, and at most $40{,}000/k-H$ & 100 paths & input capped (the model has no hard limit); all targets jointly; patch size ``auto''; uni2ts installed without its dependency pins, which require PyTorch $<$ 2.5\\
Sundial (base) & \texttt{thuml/\allowbreak sundial-base-128m} @\texttt{3212e42}; transformers 4.40.1 & 2025-05-14 & 2{,}880 & 100 paths & 100 samples (README example: 20)\\
Toto & \texttt{Datadog/\allowbreak Toto-Open-\allowbreak Base-1.0} @\texttt{0411ceb}; toto-ts 0.2.0 & 2025-05-06 & 4{,}096 & 100 paths & 100 samples (README example: 256); all targets jointly\\
\midrule
Seasonal naive & own code & -- & 5{,}000 & 100 identical paths & season length $m$ from the task card\\
ETS & statsforecast 2.1.1, AutoETS & -- & 5{,}000 & 100 simulated paths & no seasonal term if $m>24$ (statsforecast's rule) or if the input is shorter than $2m$\\
ARIMA & statsforecast 2.1.1, AutoARIMA & -- & 1{,}000 & 100 simulated paths & seasonal only if $m\le 24$; input capped at 1{,}000 steps to bound run time\\
\bottomrule
\end{tabular}
\end{table*}

\subsection{Training-data leakage}
\paragraph{Dates.} The first forecast step of any 2026 task is 2026-01-01 (task 09, Wikimedia page views); the latest input of that window ends on 2025-12-31.
For every TSFM, the weights file we ran was in its repository by 2025-10-30 at the latest (Chronos-2), so their training data cannot contain any value of a 2026 window (Table~\ref{tab:systems}).
For FlowState we ran revision r1.0, whose weights were committed on 2025-09-11. Its later revision r1.1 was first committed on 2026-04-24, after the start of 471 of the 1{,}079 evaluation periods, so we do not use it.
The fev-bench reading in \S\ref{sec:motivation} predates the benchmark and used r1.1 through fev-bench's own wrapper; it involves no 2026 data.
The statistical models are fitted on each input alone and have no training data.

\paragraph{Overlap of sources.} Before any model was scored, we recorded for each TSFM and each task whether its training data contain the task's source, using only documentation: model cards, papers, the leakage flags that model authors report to fev-bench (v0.8.0), and the GIFT-Eval leaderboard configurations.
The matrix has 1{,}705 rows: 11 TSFMs, eight of which we evaluate, times the 100 fev-bench tasks and the 55 2026 tasks.
A cell is \emph{leaked} if the model's authors or fev-bench flag the dataset (any part of it, at the same frequency, used in training), \emph{source overlap} if the same source is in the documented corpus but the evaluated period is not shown to be, \emph{clean} if the corpus is documented and does not contain the source or the authors exclude it, and \emph{unknown} if the corpus is not documented well enough to decide.
Table~\ref{tab:leakage} gives the counts for the eight TSFMs we evaluate.
On the 2026 tasks no cell is leaked; source overlap there means that a documented corpus contains earlier years of the same source, for example FRED-MD for the H.8 bank-credit tasks.
Chronos-Bolt and Sundial are unknown on most tasks because their training corpora are not fully published.
The results in this paper are not filtered by this matrix. fev-bench is reported separately from the 2026 tasks for this reason (\S\ref{sec:benchmark}).

\par\medskip\noindent\begin{minipage}{\columnwidth}
\centering\small
\setlength{\tabcolsep}{3.5pt}
\captionof{table}{Documented training-data overlap: number of tasks per status for each evaluated TSFM (built from documentation before any model was scored). 2026 tasks: 55; fev-bench: 100. For Moirai-1.1 the matrix uses the documented corpus of Moirai 1.x (LOTSA).}
\label{tab:leakage}
\begin{tabular}{@{}l rrr rrr@{}}
\toprule
 & \multicolumn{3}{c}{2026 tasks} & \multicolumn{3}{c}{fev-bench}\\
\cmidrule(lr){2-4}\cmidrule(l){5-7}
TSFM & overlap & unknown & clean & leaked & overlap & unknown\\
\midrule
Chronos-2 & 2 & 0 & 53 & 0 & 0 & 0\\
Chronos-Bolt & 0 & 52 & 3 & 0 & 0 & 86\\
TiRex & 3 & 0 & 52 & 1 & 7 & 0\\
TimesFM-2.5 & 6 & 0 & 49 & 10 & 9 & 1\\
FlowState & 3 & 4 & 48 & 8 & 8 & 4\\
Moirai-1.1 & 6 & 0 & 49 & 0 & 30 & 1\\
Sundial & 0 & 52 & 3 & 1 & 2 & 66\\
Toto & 7 & 0 & 48 & 8 & 11 & 1\\
\bottomrule
\end{tabular}
\end{minipage}\par\medskip

\subsection{Compute}
All runs used one host with two Intel Xeon Gold 6530 CPUs (128 threads) and NVIDIA RTX PRO 6000 Blackwell Max-Q GPUs (96\,GB each).
Each TSFM ran on one GPU, except Toto, whose tasks were split over two GPUs; the statistical models ran on CPU with 24 or 48 worker processes.
The GPUs were shared with other jobs, so the times in Table~\ref{tab:compute} are approximate.
The three task sets have 26{,}106 (2026), 212{,}612 (fev-bench) and 36{,}000 (synthetic) forecast requests, one per series and evaluation period with all targets together.

\par\medskip\noindent\begin{minipage}{\columnwidth}
\centering\small
\captionof{table}{Forecasting time in hours, summed over tasks (model loading and request building excluded). TSFMs: one GPU. Statistical models: CPU wall time. $^{*}$FlowState: CPU for the 2026 and synthetic tasks and for 20 of the 100 fev-bench tasks, GPU for the others (0.19 hours).}
\label{tab:compute}
\begin{tabular}{@{}lrr@{}}
\toprule
System & 2026 tasks & all three sets\\
\midrule
Chronos-2 & 0.03 & 0.34\\
Chronos-Bolt & 0.05 & 0.25\\
TiRex & 0.05 & 3.29\\
TimesFM-2.5 & 2.38 & 6.60\\
FlowState$^{*}$ & 2.08 & 6.80\\
Moirai-1.1 & 3.56 & 13.07\\
Sundial & 0.39 & 1.61\\
Toto & 2.03 & 6.14\\
\midrule
All TSFMs & 10.57 & 38.10\\
\midrule
Seasonal naive & 0.00 & 0.02\\
ETS & 0.46 & 16.48\\
ARIMA & 4.23 & 35.09\\
\bottomrule
\end{tabular}
\end{minipage}\par\medskip

\subsection{What was fixed, and when}
All dates are in Japan Standard Time and are taken from the benchmark's freeze log and its version-control history.
\begin{itemize}
  \item \textbf{2026-11-26 and 2026-11-27.} The freeze log records SHA-256 hashes of the task-selection rules, the plan, the task specification and the annotation of documented relations, first on 2026-11-26 and again on 2026-11-27 after an audit. The selection rules, the annotation and the selected fev-bench questions still match the second entry; the plan and the task specification were amended once more on 2026-11-27, before any model was run.
  \item \textbf{2026-11-27.} The task cards of the 55 2026 tasks (questions, tolerances, relations and their documentation) and the 32 synthetic tasks were committed, and the definition of deployment success was adopted.
  \item \textbf{2026-11-28.} While the scorer was validated on reference forecasts only, two rules were corrected: the realism gate's reference rate uses the evaluation windows, and a fact or relation is not asked where the ground truth breaks it (\S\ref{sec:benchmark}).
  \item \textbf{2026-11-30.} The first model scores were read. The ARIMA input cap of 1{,}000 steps was set on this day to bound run time; ARIMA was first run later that day.
  \item \textbf{After the first scores.} Two variants were added and are labelled post hoc wherever they appear: post-processing applied to the delivered quantiles (2026-11-30) and the same wrapper for sample-path systems (2026-12-02) (Appendix~\ref{app:conditions}).
\end{itemize}

\subsection{Release}
The code (request builder, model adapters, scorer, task-building and download scripts, and analysis), the task cards and the scored results, including per-question pass rates, will be released.
The run record of every task gives the versions, commits, weights hashes and settings listed above.
The raw forecasts of the eleven systems take 26\,GB for one seed over the three task sets, of which 5.1\,GB are for the 2026 tasks.

\section{Results per 2026 Task}
\label{app:pertask}
\begin{figure*}[p]
  \centering
  \includegraphics[width=\textwidth]{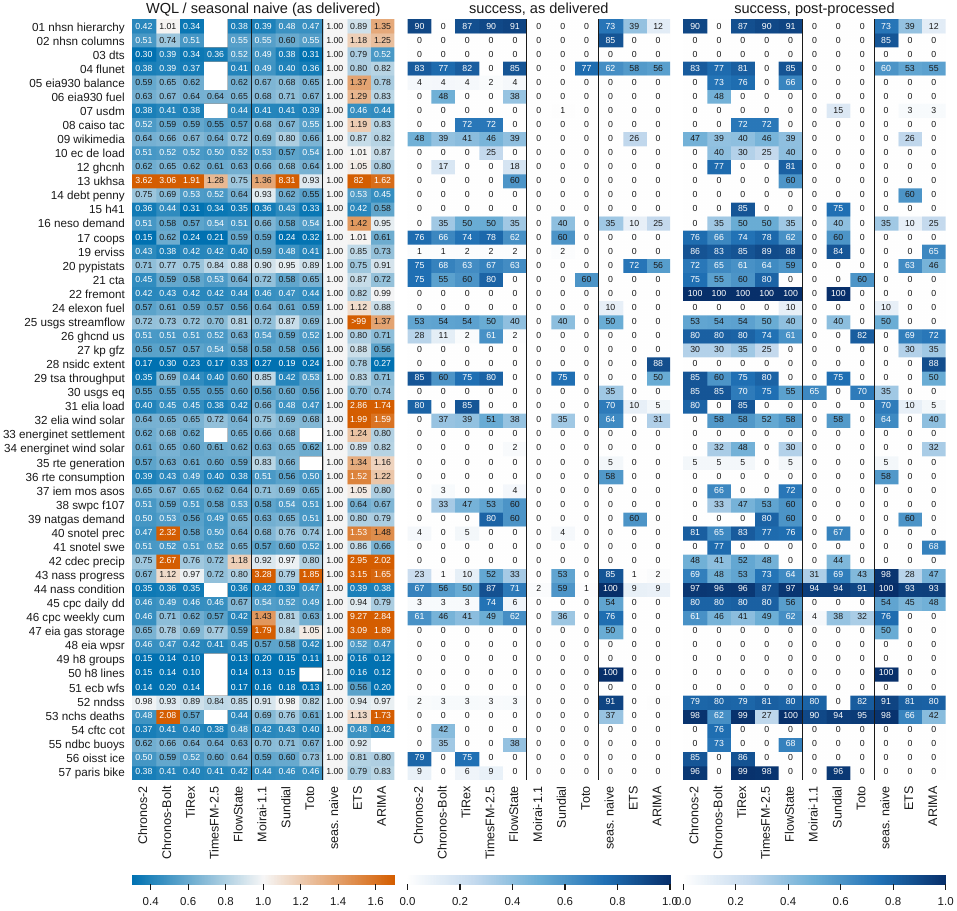}
  \caption{The 54 scored 2026 tasks (native data). Left: WQL relative to seasonal naive, as delivered (below 1 = better than seasonal naive; ``$>$99'': ETS diverges on task 25). Middle and right: deployment success in percent of windows, as delivered and post-processed (post-hoc for quantile-only TSFMs). Columns: quantile-only TSFMs, sample-path TSFMs, statistical models. A blank cell: the WQL is undefined because some series of the task have no valid ground truth for it.}
  \label{fig:pertask}
\end{figure*}

Figure~\ref{fig:pertask} shows every system on every scored 2026 task. Three patterns are visible. First, WQL is uniform: almost every TSFM is well below seasonal naive on almost every task, so WQL separates systems only by small margins. Second, success is not: it varies from 0 to 100\% across tasks for the same system, and on several tasks one TSFM succeeds on most windows while another with nearly the same WQL succeeds on none (e.g., TiRex and Chronos-Bolt on task 31). Third, the sample-path TSFMs (Moirai-1.1, Sundial, Toto) have WQL close to the quantile-only TSFMs but succeed on few tasks, mostly because their paths fail the realism gate (Figure~\ref{fig:layers}).

\section{Results on All Three Task Sets}
Table~\ref{tab:mainall} gives deployment success and WQL on the synthetic, 2026 and fev-bench tasks. The post-processed score of quantile-only systems in this table is the post-hoc version; the pre-registered version is in Appendix~\ref{app:prereg}.
\begin{table*}[t]
\centering
\small
\setlength{\tabcolsep}{4.5pt}
\caption{All three task sets (synthetic: the 28 regular tasks). Deployment success (mean over tasks of the share of successful windows; 95\% task-bootstrap interval in brackets for the post-processed score). \emph{as delivered}: the system's own output (quantile-only systems through the Schaake wrapper). \emph{post-proc.}: a fixed post-processor (clip to bounds, round integers, monotone cumulative totals, per-item reconciliation); for quantile-only systems it is also applied to the delivered quantiles, the post-hoc form, decided after the first scores were seen (pre-registered variant in Appendix~\ref{app:prereg}). Rel.\ WQL: geometric mean over tasks of WQL divided by that of seasonal naive (lower is better). The task sets are never pooled.}
\label{tab:mainall}
\begin{tabular}{l ccc ccc ccc}
\toprule
 & \multicolumn{3}{c}{Synthetic tasks} & \multicolumn{3}{c}{2026 tasks} & \multicolumn{3}{c}{fev-bench tasks}\\
\cmidrule(lr){2-4}\cmidrule(lr){5-7}\cmidrule(lr){8-10}
System & delivered & post-proc. & rel.\ WQL & delivered & post-proc. & rel.\ WQL & delivered & post-proc. & rel.\ WQL\\
\midrule
\multicolumn{10}{l}{\emph{Quantile-only TSFMs}}\\
Chronos-2 & 0.21 & 0.42 {\scriptsize[0.27, 0.57]} & 0.49 & 0.18 & 0.34 {\scriptsize[0.24, 0.45]} & 0.48 & 0.37 & 0.50 {\scriptsize[0.42, 0.58]} & 0.52\\
Chronos-Bolt & 0.26 & 0.53 {\scriptsize[0.36, 0.69]} & 0.53 & 0.15 & 0.37 {\scriptsize[0.28, 0.46]} & 0.59 & 0.29 & 0.41 {\scriptsize[0.33, 0.49]} & 0.58\\
TiRex & 0.22 & 0.48 {\scriptsize[0.31, 0.64]} & 0.51 & 0.19 & 0.41 {\scriptsize[0.31, 0.51]} & 0.49 & 0.34 & 0.48 {\scriptsize[0.40, 0.56]} & 0.56\\
TimesFM-2.5 & 0.21 & 0.48 {\scriptsize[0.33, 0.64]} & 0.51 & 0.21 & 0.33 {\scriptsize[0.24, 0.43]} & 0.52 & 0.35 & 0.45 {\scriptsize[0.37, 0.53]} & 0.52\\
FlowState & 0.08 & 0.16 {\scriptsize[0.05, 0.28]} & 0.58 & 0.17 & 0.34 {\scriptsize[0.25, 0.44]} & 0.52 & 0.25 & 0.32 {\scriptsize[0.25, 0.40]} & 0.58\\
\multicolumn{10}{l}{\emph{Sample-path TSFMs}}\\
Moirai-1.1 & 0.00 & 0.07 {\scriptsize[0.00, 0.15]} & 0.55 & 0.00 & 0.07 {\scriptsize[0.02, 0.13]} & 0.60 & 0.06 & 0.18 {\scriptsize[0.12, 0.25]} & 0.64\\
Sundial & 0.02 & 0.09 {\scriptsize[0.00, 0.19]} & 0.59 & 0.08 & 0.19 {\scriptsize[0.11, 0.29]} & 0.57 & 0.15 & 0.18 {\scriptsize[0.12, 0.24]} & 0.64\\
Toto & 0.00 & 0.09 {\scriptsize[0.00, 0.18]} & 0.51 & 0.03 & 0.10 {\scriptsize[0.04, 0.17]} & 0.53 & 0.07 & 0.23 {\scriptsize[0.16, 0.31]} & 0.61\\
\multicolumn{10}{l}{\emph{Statistical}}\\
Seasonal naive & 0.26 & 0.31 {\scriptsize[0.17, 0.47]} & 1.00 & 0.21 & 0.22 {\scriptsize[0.14, 0.32]} & 1.00 & 0.29 & 0.29 {\scriptsize[0.22, 0.36]} & 1.00\\
ETS & 0.24 & 0.49 {\scriptsize[0.36, 0.61]} & 0.74 & 0.05 & 0.14 {\scriptsize[0.07, 0.21]} & 3.06 & 0.15 & 0.30 {\scriptsize[0.23, 0.38]} & 1.01\\
ARIMA & 0.29 & 0.61 {\scriptsize[0.48, 0.73]} & 0.55 & 0.06 & 0.17 {\scriptsize[0.10, 0.24]} & 0.79 & 0.19 & 0.35 {\scriptsize[0.28, 0.42]} & 0.79\\
\midrule
Block bootstrap (reference) & 0.40 & & 0.93 & 0.30 & & 1.09 & 0.31 & & 1.03\\
Last value (reference) & 0.04 & & 1.00 & 0.05 & & 1.06 & 0.06 & & 1.15\\
\bottomrule
\end{tabular}
\end{table*}

\section{Scoring Conditions}
\label{app:conditions}
Table~\ref{tab:conditions} lists the scoring conditions. Every number in the paper names its condition.
\begin{table}[h]
\centering\small
\setlength{\tabcolsep}{2.5pt}
\caption{Scoring conditions. \emph{Pre-registered}: fixed before any model was scored.}
\label{tab:conditions}
\begin{tabular}{@{}>{\raggedright}p{0.25\columnwidth}>{\raggedright}p{0.3\columnwidth}>{\raggedright\arraybackslash}p{0.3\columnwidth}l@{}}
\toprule
Condition & Paths of a quantile-only system & Facts judged on & When\\
\midrule
As delivered (official) & Schaake wrapper & delivered values & pre-registered\\
Post-processed (v1.0) & wrapper paths post-processed & delivered values (quantile-only); post-processed paths (others) & pre-registered\\
After the law fix (v1.1 official) & wrapper paths post-processed & post-processed quantiles & after v1.0 scores\\
Other wrapper forms & independent or comonotone wrapper & delivered values & pre-registered\\
Same wrapper for all & sample-path systems: paths reduced to 9 quantiles, then Schaake & post-processed quantiles & post hoc\\
\bottomrule
\end{tabular}
\end{table}

\section{Scoring Details}
\begin{itemize}
  \item \textbf{Answers.} The same rule is applied to the ground truth and to every delivered path. Decision: ``yes'' if at least half of the paths exceed the threshold. Roughness and spike size: the median of the statistic over paths. Facts: every delivered value (paths, or the quantile levels of quantile-only systems). Relations: every path.
  \item \textbf{Threshold.} The 95th percentile of the most recent input, over a look-back of a fixed number of steps given on the task card. Two 2026 tasks also ask about a published fixed level: the minor flood level of each tide station (task 17) and Kp $\geq$ 5 and $\geq$ 6 (task 27).
  \item \textbf{Sampling.} On the 2026 and fev-bench tasks, decisions and realism are scored on a random sample of at most 500 series-windows per task. Forecasts delivered in single precision get a small extra tolerance for rounding.
  \item \textbf{Truth filter.} A fact or relation is asked on a window only where the ground truth satisfies it within tolerance, so errors in the published data never fail a system.
  \item \textbf{Uninformative decisions.} A decision whose answer in 2025 was ``yes'' in fewer than 5\% or more than 95\% of windows, or that a constant answer passes on at least 95\% of windows before the evaluation period, is not asked.
  \item \textbf{Impostors.} Used in the admission test: step-shuffled: the exact paths with their values permuted independently at each step. Rank-locked (comonotone): every path keeps the same rank at all steps. Gaussian copula: correlation 0.5 between steps. All three have exactly the exact forecast's distribution at each step.
  \item \textbf{Wrapper.} A quantile-only forecast is turned into 100 paths by reading its quantile function at sampled ranks. The ranks are copied from stretches of its own input (Schaake wrapper), drawn independently at each step, or kept the same at all steps (comonotone).
  \item \textbf{Accuracy guard.} The window's WQL must be at most $1.1\times$ that of seasonal naive. Appendix~\ref{app:sens} varies the factor and the reference.
\end{itemize}

\section{Sensitivity}
\label{app:sens}
Table~\ref{tab:sens} varies the accuracy guard and the realism gate. Changing the guard factor or its reference moves each TSFM by at most 0.06 and changes the order of the quantile-only TSFMs only between systems that are tied or within 0.01; seasonal naive and ETS drop most when climatology is the reference. Measuring the ground truth's in-band share before the evaluation period lowers the quantile-only TSFMs on fev-bench, which stay above seasonal naive; on the 2026 tasks it moves systems by up to 0.04 in either direction and moves Chronos-2 and FlowState above Chronos-Bolt.
\begin{table}[!t]
\centering
\footnotesize
\setlength{\tabcolsep}{2.5pt}
\caption{Sensitivity of deployment success (post-processed; post-hoc version for quantile-only systems) to the accuracy guard and the realism gate. Main: WQL at most $1.1\times$ that of seasonal naive, and the truth's in-band share measured on the evaluation windows. $1.0\times$, $1.25\times$: other guard factors. Clim.: climatology instead of seasonal naive as the guard's reference. Pre: the truth's in-band share measured on windows before the evaluation period.}
\label{tab:sens}
\begin{tabular}{l l ccccc}
\toprule
Tasks & System & main & $1.0\times$ & $1.25\times$ & clim. & pre\\
\midrule
synthetic & Chronos-2 & 0.42 & 0.42 & 0.42 & 0.40 & 0.39\\
 & Chronos-Bolt & 0.53 & 0.52 & 0.53 & 0.47 & 0.55\\
 & TiRex & 0.48 & 0.47 & 0.48 & 0.45 & 0.50\\
 & TimesFM-2.5 & 0.48 & 0.48 & 0.49 & 0.45 & 0.45\\
 & FlowState & 0.16 & 0.16 & 0.16 & 0.14 & 0.18\\
 & Moirai-1.1 & 0.07 & 0.06 & 0.07 & 0.05 & 0.07\\
 & Sundial & 0.09 & 0.09 & 0.09 & 0.08 & 0.09\\
 & Toto & 0.09 & 0.08 & 0.09 & 0.09 & 0.06\\
 & Seasonal naive & 0.31 & 0.18 & 0.31 & 0.08 & 0.29\\
 & ETS & 0.49 & 0.46 & 0.51 & 0.28 & 0.45\\
 & ARIMA & 0.61 & 0.60 & 0.62 & 0.52 & 0.61\\
\midrule
2026 & Chronos-2 & 0.34 & 0.34 & 0.35 & 0.35 & 0.37\\
 & Chronos-Bolt & 0.37 & 0.36 & 0.38 & 0.38 & 0.33\\
 & TiRex & 0.41 & 0.40 & 0.42 & 0.42 & 0.40\\
 & TimesFM-2.5 & 0.33 & 0.33 & 0.34 & 0.34 & 0.32\\
 & FlowState & 0.34 & 0.33 & 0.35 & 0.34 & 0.37\\
 & Moirai-1.1 & 0.07 & 0.07 & 0.07 & 0.06 & 0.07\\
 & Sundial & 0.19 & 0.19 & 0.20 & 0.21 & 0.17\\
 & Toto & 0.10 & 0.10 & 0.11 & 0.10 & 0.14\\
 & Seasonal naive & 0.22 & 0.20 & 0.22 & 0.14 & 0.24\\
 & ETS & 0.14 & 0.13 & 0.15 & 0.14 & 0.14\\
 & ARIMA & 0.17 & 0.16 & 0.18 & 0.16 & 0.17\\
\midrule
fev-bench & Chronos-2 & 0.50 & 0.49 & 0.51 & 0.49 & 0.41\\
 & Chronos-Bolt & 0.41 & 0.39 & 0.41 & 0.40 & 0.35\\
 & TiRex & 0.48 & 0.46 & 0.49 & 0.47 & 0.39\\
 & TimesFM-2.5 & 0.45 & 0.44 & 0.45 & 0.44 & 0.36\\
 & FlowState & 0.32 & 0.31 & 0.33 & 0.32 & 0.31\\
 & Moirai-1.1 & 0.18 & 0.17 & 0.18 & 0.17 & 0.16\\
 & Sundial & 0.18 & 0.17 & 0.19 & 0.18 & 0.16\\
 & Toto & 0.23 & 0.22 & 0.24 & 0.22 & 0.20\\
 & Seasonal naive & 0.29 & 0.29 & 0.29 & 0.16 & 0.24\\
 & ETS & 0.30 & 0.29 & 0.31 & 0.27 & 0.23\\
 & ARIMA & 0.35 & 0.33 & 0.36 & 0.33 & 0.28\\
\bottomrule
\end{tabular}
\end{table}

\section{Seed Robustness}
\label{app:seeds}
The main results use seed 0. Quantile-only TSFMs return the same quantiles for the same input, so only the random draw of our wrapper can change; we rescore them with wrapper seeds 1 and 2. Moirai, Sundial, Toto and ETS draw their own sample paths and are rerun with seeds 1 and 2. ARIMA (about 350 CPU hours per seed) and the block bootstrap were not rerun; seasonal naive has no randomness. Success moves by at most 4.2 points as delivered and 5.5 points after the law fix, both for TiRex through the wrapper's draw (Table~\ref{tab:seeds}). Under every seed, the quantile-only TSFMs succeed on 14--21\% of windows as delivered (seasonal naive: 21\%) and on 32--41\% after the law fix. The WQL of the sample-path TSFMs changes by at most 0.6\%. WQL and success pick different winners on 33.1\%, 33.8\% and 33.1\% of the system pairs for seeds 0, 1 and 2. After the law fix, the five quantile-only TSFMs rank above seasonal naive, which ranks above Sundial, ARIMA, ETS, Toto and Moirai, under every seed; only the order among the five quantile-only TSFMs changes. The action costs of Section~\ref{sec:decisions} use seed 0.
\begin{table}[h]
\caption{Success (\% of windows, 2026 tasks) under three seeds. For quantile-only TSFMs the seed is the wrapper's; for the others it is the system's own.}
\label{tab:seeds}
\small
\begin{tabular}{lrrrrrr}
\toprule
 & \multicolumn{3}{c}{As delivered} & \multicolumn{3}{c}{After the law fix}\\
\cmidrule(lr){2-4}\cmidrule(lr){5-7}
System & 0 & 1 & 2 & 0 & 1 & 2\\
\midrule
Chronos-2 & 17.6 & 17.4 & 19.0 & 34.1 & 35.5 & 35.8\\
Chronos-Bolt & 14.7 & 14.2 & 14.2 & 37.1 & 34.8 & 36.4\\
TiRex & 19.1 & 17.4 & 14.9 & 41.2 & 37.5 & 35.7\\
TimesFM-2.5 & 21.5 & 21.5 & 21.5 & 33.4 & 33.2 & 32.1\\
FlowState & 17.0 & 18.1 & 16.4 & 34.4 & 36.7 & 34.6\\
\midrule
Moirai-1.1 & 0.0 & 0.0 & 0.1 & 6.7 & 6.7 & 6.7\\
Sundial & 7.5 & 7.8 & 7.9 & 19.5 & 21.0 & 19.8\\
Toto & 2.5 & 1.4 & 2.6 & 10.3 & 10.2 & 11.7\\
ETS & 5.3 & 6.5 & 5.1 & 13.6 & 15.0 & 13.4\\
Seasonal naive & 21.1 & 21.1 & 21.1 & 22.4 & 22.4 & 22.4\\
\bottomrule
\end{tabular}
\end{table}

\section{Failure Breakdown per System}
Table~\ref{tab:taxonomy} gives, for each system on the 2026 tasks, the share of windows by the first check that fails. Figure~\ref{fig:layers} draws these rows.
\begin{table}[t]
\centering
\footnotesize
\setlength{\tabcolsep}{2.5pt}
\caption{Where windows fail on the 2026 tasks: share of windows by the first failing check, in the order fact, relation, decision, realism gate, accuracy guard. The remaining share succeeds. +post: post-hoc version for quantile-only systems.}
\label{tab:taxonomy}
\begin{tabular}{l ccccc c}
\toprule
System & fact & relation & decision & realism & guard & success\\
\midrule
Chronos-2 & 0.36 & 0.21 & 0.11 & 0.14 & 0.01 & 0.18\\
Chronos-2 +post & 0.01 & 0.08 & 0.28 & 0.26 & 0.03 & 0.34\\
Chronos-Bolt & 0.37 & 0.20 & 0.13 & 0.13 & 0.02 & 0.15\\
Chronos-Bolt +post & 0.00 & 0.09 & 0.30 & 0.18 & 0.06 & 0.37\\
TiRex & 0.37 & 0.21 & 0.12 & 0.10 & 0.01 & 0.19\\
TiRex +post & 0.00 & 0.09 & 0.29 & 0.17 & 0.04 & 0.41\\
TimesFM-2.5 & 0.22 & 0.21 & 0.20 & 0.13 & 0.02 & 0.21\\
TimesFM-2.5 +post & 0.04 & 0.08 & 0.29 & 0.23 & 0.03 & 0.33\\
FlowState & 0.37 & 0.20 & 0.12 & 0.12 & 0.02 & 0.17\\
FlowState +post & 0.00 & 0.09 & 0.31 & 0.22 & 0.03 & 0.34\\
Moirai-1.1 & 0.42 & 0.22 & 0.15 & 0.21 & 0.00 & 0.00\\
Moirai-1.1 +post & 0.01 & 0.08 & 0.36 & 0.46 & 0.03 & 0.07\\
Sundial & 0.37 & 0.22 & 0.12 & 0.20 & 0.02 & 0.08\\
Sundial +post & 0.00 & 0.09 & 0.33 & 0.35 & 0.04 & 0.19\\
Toto & 0.41 & 0.22 & 0.14 & 0.19 & 0.00 & 0.03\\
Toto +post & 0.04 & 0.09 & 0.29 & 0.45 & 0.02 & 0.10\\
Seasonal naive & 0.05 & 0.00 & 0.42 & 0.32 & 0.00 & 0.21\\
Seasonal naive +post & 0.01 & 0.00 & 0.44 & 0.32 & 0.00 & 0.22\\
ETS & 0.41 & 0.22 & 0.13 & 0.16 & 0.03 & 0.05\\
ETS +post & 0.01 & 0.08 & 0.34 & 0.38 & 0.05 & 0.14\\
ARIMA & 0.41 & 0.22 & 0.14 & 0.14 & 0.03 & 0.06\\
ARIMA +post & 0.01 & 0.08 & 0.34 & 0.33 & 0.07 & 0.17\\
\bottomrule
\end{tabular}
\end{table}

\section{Reference Forecasts on the Synthetic Tasks}
\label{app:validity}
Table~\ref{tab:phased} lists every reference forecast of Figure~\ref{fig:validity}, with the same names, and a few more. The target-shuffled impostor reorders the paths independently for each target series, which breaks the dependence between targets; it applies only to the 9 tasks with several targets.
\begin{table}[h]
  \centering\footnotesize
  \caption{Deployment success of forecasts that are not models, on the 28 regular synthetic tasks (mean over tasks).}
  \label{tab:phased}
  \begin{tabular}{@{}lc@{}}
    \toprule
    Reference forecast & Success \\
    \midrule
    What actually happened, delivered as the forecast & 1.000 \\
    Exact forecast (paths) & 0.779 \\
    Gaussian approx.\ + post-processing & 0.725 \\
    Exact quantiles, wrapper paths, facts on paths, + post-processing & 0.536 \\
    Exact quantiles, facts on quantiles (as for quantile-only models) & 0.422 \\
    Block bootstrap (copies a past block) & 0.402 \\
    Gaussian approx.\ (exact mean, variance and correlation) & 0.332 \\
    Exact quantiles, wrapper paths, facts on paths & 0.328 \\
    Seasonal naive & 0.257 \\
    Rank-locked impostor (same WQL) & 0.070 \\
    Last value & 0.036 \\
    Step-shuffled impostor (same WQL) & 0.022 \\
    Target-shuffled impostor (same WQL; 9 tasks) & 0.000 \\
    \midrule
    Best trivial forecaster per task (chosen with hindsight) & 0.510 \\
    \bottomrule
  \end{tabular}
\end{table}

\section{Motivation Details: Cycles Counted in Samples, and Level Shifts}
\label{app:motivation}
\paragraph{Large per-step wins on fev-bench.}\label{sec:motivation} Before building the benchmark, we analysed frozen TSFMs on fev-bench and on public pretraining corpora; none of these analyses is part of the benchmark's evaluation. We mark each as \emph{native} (data as published) or \emph{constructed} (data changed by us).

\begin{figure}[h]
  \centering
  \includegraphics[width=\columnwidth]{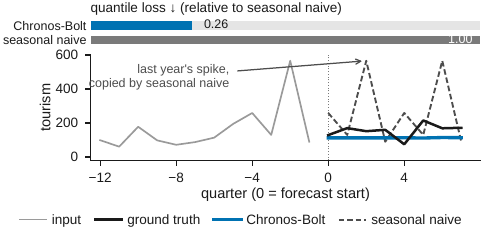}
  \caption{\textbf{A large per-step win can come from a poor baseline rather than a predicted pattern.} One of the 24 sampled fev-bench windows (quarterly tourism, native). Seasonal naive repeats last year's spike; Chronos-Bolt's forecast median is a flat line and has a 74\% lower quantile loss over all nine quantiles (bars above the plot, relative to seasonal naive).}
  \label{fig:flatline}
\end{figure}

We read 24 fev-bench windows, sampled at random among those where five TSFMs (Chronos-Bolt, Chronos-2, TiRex, TimesFM-2.5 and FlowState) all beat seasonal naive by at least a factor of two in per-step error (native). In about half of these 24 windows, the winning forecasts are flat lines. They win because seasonal naive copied noise, an outlier or a spike from the previous season, not because the model predicted a pattern. In Figure~\ref{fig:flatline}, Chronos-Bolt's flat line has a 74\% lower quantile loss than seasonal naive. A large per-step win can thus come from a poor baseline rather than from a predicted pattern; per-step error does not tell the two apart, while a question about the path, such as whether it is as rough as the series (\S\ref{sec:success}), asks about the pattern directly.

\begin{figure}[h]
  \centering
  \includegraphics[width=\columnwidth]{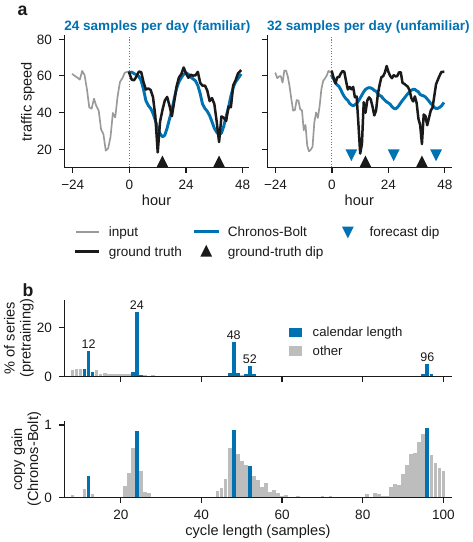}
  \caption{\textbf{A TSFM follows a daily cycle only at a familiar sampling rate, and copies the cycle lengths that are common in pretraining data.} (a) One day of real traffic speed, given to Chronos-Bolt at 24 and at 32 samples per day (one of 480 test days; constructed); black triangles mark the real daily dips, blue triangles the forecast's dips. (b) Top: how common each cycle length is in two public pretraining corpora (native). Bottom: how much Chronos-Bolt copies a segment of each length that is repeated twice in its input (copy gain: 1 = copies it exactly, 0 = ignores it; constructed). Blue: within one sample of 12, 24, 48, 52 or 96.}
  \label{fig:cycles}
\end{figure}

\paragraph{Sampling rate.} We gave four frozen TSFMs (Chronos-Bolt, Chronos-2, TiRex and TimesFM-2.5) one day of real traffic speed and asked for the next two days. When the day is recorded at 24 samples, the forecasts continue the daily pattern. Recorded at 32 samples, the real traffic still repeats every 24 hours, that is, every 32 samples, but most forecasts repeat the last 24 samples: we count a forecast as doing so when it best matches the input shifted by 23 to 25 samples, and over 480 test inputs 51\% to 85\% of forecasts do, depending on the model (Figure~\ref{fig:cycles}a). For Chronos-Bolt we checked 13 days on which the next two days really did repeat the input day. At 24 samples per day the forecast follows the ground truth (median correlation 0.74); at 32 samples per day it moves against it ($-0.27$).

\paragraph{Pretraining corpora.} We measured the dominant cycle length of every series in the GIFT-Eval pretraining collection and the Chronos training data. Of the series with a cycle between 8 and 100 samples, 75\% have it within one sample of a few \emph{calendar lengths}: the number of samples in a day, a week or a year at common recording rates (7, 12, 24, 48, 52, 60 or 96; Figure~\ref{fig:cycles}b, top).

\begin{figure*}[h]
  \centering
  \includegraphics[width=0.85\textwidth]{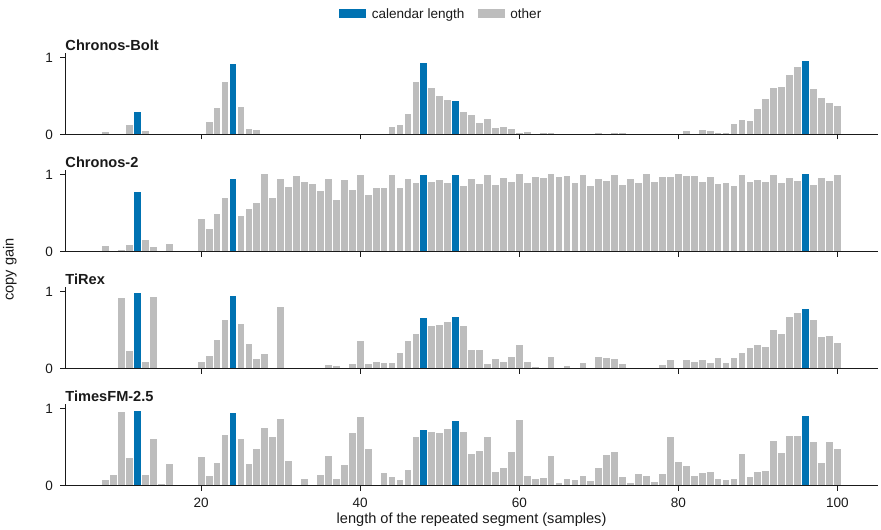}
  \caption{\textbf{All four TSFMs copy calendar-length segments; Chronos-2 also copies most other lengths.} Copy gain by segment length (input: a random segment repeated twice; constructed; 1 = copies it exactly, 0 = ignores it). Blue bars: 12, 24, 48, 52 and 96 samples.}
  \label{fig:lagscan}
\end{figure*}

\paragraph{Copy gain.} We gave the models an input that holds a random smooth segment repeated twice (plus 5\% noise). The copy gain is the slope of a regression of the forecast on the continuation that repeats the segment, both centred: 1 means the forecast copies the segment, 0 means it ignores it. Chronos-Bolt copies segments of calendar lengths and largely ignores the others (Figure~\ref{fig:cycles}b, bottom). TiRex copies these strongly and a few other lengths below 30. TimesFM-2.5 copies the calendar lengths and many others. Chronos-2 copies almost every length above 24 (Figure~\ref{fig:lagscan}). This agrees with reports that TSFMs forecast well mainly at sampling frequencies common in pretraining~\cite{flowstate,dhekane2026sfinvariance}.

\paragraph{Pretraining from scratch.} We trained small patch-based transformers on synthetic series whose cycle lengths are drawn either from calendar lengths or log-uniformly between 8 and 100 samples, mixing the two sources in seven proportions (0, 5, 10, 20, 35, 50 and 100\% off-calendar), with one to three seeds each. A model's \emph{calendar preference} is its mean copy gain at calendar lengths minus its mean copy gain at other lengths. It is 0.92 with no off-calendar cycles, 0.77 at 5\%, 0.56 at 10\%, 0.33 at 20\%, 0.18 at 35\%, 0.13 at 50\% and 0.03 at 100\%: the preference is learned from the data.

\paragraph{Related work on sampling rate.} On series resampled to a range of intervals, several TSFMs match FlowState only at common frequencies that were likely seen during pretraining~\cite{flowstate}. For sensor data, TSFMs are not invariant to sampling frequency, but the loss depends more on how far the native rate exceeds the fastest changes the task needs than on the model~\cite{dhekane2026sfinvariance}. Our analysis traces the effect to how often each cycle length, counted in samples, appears in the pretraining corpora. Temporal hierarchies~\cite{athanasopoulos2017thief} reconcile forecasts across aggregation levels.

\paragraph{Level shifts.} A benchmark must also show what models do well. Over 3{,}504 level shifts in 78 fev-bench tasks (a new level at least four standard deviations from the old one, held over the last steps of the input; native), we read from each forecast's quantiles the probability that a value lies beyond the midpoint between the old and the new level. This probability is high for shifts that persisted and low for shifts that reverted (AUC 0.88 to 0.91). The synthetic tasks keep this question as a contrast pair (\S\ref{sec:benchmark}).

\paragraph{fev-bench.} Its 100 tasks use ten seasonal periods: 1, 4, 7, 12, 24, 48, 96, 144, 288 and 1440 samples, all calendar counts at common recording rates. Where fev-bench offers one dataset at several frequencies, the coarser versions are averages of the finer one in 4 of the 5 cases we checked. On the 62 tasks with a seasonal period above 1, we measured the \emph{seasonal strength} of the forecast and of the actual future (the slope of a regression of its values on the last season's values). In 60 of the 62 tasks, the best of five models reproduces the season within 0.1 of the ground truth, in the median over windows: the failure of Figure~\ref{fig:cycles}a does not show on these tasks.

\clearpage
\section{Pre-registered Variants of Quantile-only Systems}
\label{app:prereg}
Under the pre-registered rule, facts of a quantile-only system are judged on its delivered quantiles, and the post-processor acts only on the paths produced by the sampling wrapper; it therefore changes relation and decision verdicts but not fact verdicts. Table~\ref{tab:prereg} gives these scores and the three wrapper forms (Schaake: ranks copied from the input; independent ranks at each step; the same rank at all steps).
\begin{table}[!t]
\centering
\small
\caption{Quantile-only systems under the pre-registered rule: deployment success with the Schaake wrapper, after post-processing the wrapper paths only (facts still judged on the delivered quantiles), and with the two other wrapper forms.}
\label{tab:prereg}
\begin{tabular}{l l ccc}
\toprule
System & variant & synthetic & 2026 & fev-bench\\
\midrule
Chronos-2 & Schaake wrapper & 0.21 & 0.18 & 0.37\\
Chronos-2 & Schaake + post-proc. & 0.23 & 0.17 & 0.37\\
Chronos-2 & independent steps & 0.02 & 0.12 & 0.23\\
Chronos-2 & same rank (comonotone) & 0.00 & 0.08 & 0.14\\
Chronos-Bolt & Schaake wrapper & 0.26 & 0.15 & 0.29\\
Chronos-Bolt & Schaake + post-proc. & 0.29 & 0.20 & 0.29\\
Chronos-Bolt & independent steps & 0.01 & 0.05 & 0.15\\
Chronos-Bolt & same rank (comonotone) & 0.00 & 0.04 & 0.11\\
TiRex & Schaake wrapper & 0.22 & 0.19 & 0.34\\
TiRex & Schaake + post-proc. & 0.25 & 0.22 & 0.34\\
TiRex & independent steps & 0.02 & 0.05 & 0.17\\
TiRex & same rank (comonotone) & 0.00 & 0.06 & 0.13\\
TimesFM-2.5 & Schaake wrapper & 0.21 & 0.21 & 0.35\\
TimesFM-2.5 & Schaake + post-proc. & 0.26 & 0.22 & 0.35\\
TimesFM-2.5 & independent steps & 0.02 & 0.07 & 0.19\\
TimesFM-2.5 & same rank (comonotone) & 0.00 & 0.09 & 0.15\\
FlowState & Schaake wrapper & 0.08 & 0.17 & 0.25\\
FlowState & Schaake + post-proc. & 0.08 & 0.20 & 0.25\\
FlowState & independent steps & 0.01 & 0.11 & 0.22\\
FlowState & same rank (comonotone) & 0.00 & 0.09 & 0.15\\
\bottomrule
\end{tabular}
\end{table}

\end{document}